\documentclass[journal]{IEEEtran}
\usepackage{cite}
\usepackage{amsmath,amssymb,amsfonts}
\usepackage{graphicx}
\usepackage[caption=false,font=footnotesize]{subfig}
\usepackage{booktabs}
\usepackage{multirow}
\usepackage{array}
\usepackage{algorithm}
\usepackage{algpseudocode}
\usepackage{xcolor}
\usepackage{url}
\usepackage[hidelinks]{hyperref}

\newcommand{\R}{\mathbb{R}}
\newcommand{\x}{\mathbf{x}}
\newcommand{\HPWL}{\operatorname{HPWL}}
\newcommand{\OF}{\operatorname{OF}}
\newcommand{\clip}{\operatorname{clip}}
\newcommand{\core}{\mathcal{C}}

\newcommand{\Net}{\mathcal{E}}
\newcommand{\Cell}{\mathcal{V}}

\begin{document}

\title{CEPlace: Nonsmooth Global Placement via Collapse--Expand Alternation}

\author{Shuai~Wang,
        Kaitong~Jiang,
        Shilian~Chen,
        Bingdong~Li,
        Peng~Yang,
        and~Aimin~Zhou%
\thanks{This work has been submitted to the IEEE for possible publication. Copyright may be transferred without notice, after which this version may no longer be accessible.}
\thanks{Shuai Wang and Kaitong Jiang contributed equally to this work. (Corresponding author: Bingdong Li.)}%
% \thanks{This work was supported in part by ...}%
\thanks{Shuai Wang is with the School of Computer Science and Technology, East China Normal University, Shanghai, China, and also with the Beijing Zhongguancun Academy, Beijing, China (e-mail: 52285901025@stu.ecnu.edu.cn).}%
\thanks{Kaitong Jiang and Bingdong Li are with the Shanghai Institute of AI for Education, East China Normal University, Shanghai, China (e-mail: 51290936012@stu.ecnu.edu.cn; bdli@cs.ecnu.edu.cn).}%
\thanks{Shilian Chen is with the School of Computer Science and Technology, East China Normal University, Shanghai, China (e-mail: shilian\_chen@stu.ecnu.edu.cn).}%
\thanks{Peng Yang is with the Department of Statistics and Data Science, and also with the Guangdong Provincial Key Laboratory of Brain-Inspired Intelligent Computation, Department of Computer Science and Engineering, Southern University of Science and Technology, Shenzhen, China (e-mail: yangp@sustech.edu.cn).}%
\thanks{Aimin Zhou is with the Shanghai Institute of AI for Education, East China Normal University, Shanghai, China, and also with the Shanghai Innovation Institute, Shanghai, China (e-mail: amzhou@cs.ecnu.edu.cn).}%
}

\markboth{ }%
{Wang \MakeLowercase{\textit{et al.}}: CEPlace: Nonsmooth Global Placement via Collapse--Expand Alternation}

\maketitle

\begin{abstract}
Mainstream global placement (GP) methods optimize smooth surrogates of wirelength and density, whereas placement quality is evaluated by the nonsmooth exact half-perimeter wirelength (HPWL) and linear total grid overflow.
Optimizing these metrics directly faces three difficulties. First, local updates rarely correct large-scale misplacement. Second, the metrics give too few update directions: the HPWL subgradient acts only on the extreme pins of a net, and the overflow derivative is zero inside connected overloaded regions. Third, during joint optimization, the overflow penalty suppresses multi-step wirelength-driven rearrangement.
We propose CEPlace, a nonsmooth GP framework. First, a learned macro-aware model predicts cluster positions to construct the starting placement and correct large-scale misplacement.
Then, CEPlace alternates two steps to supply the missing update directions and shield wirelength-driven rearrangement from the overflow penalty: a Collapse step removes the density term and rearranges cells along the HPWL subgradient within shrinking anchor boxes; an Expand step jointly optimizes wirelength and overflow, moving groups of cells with two-level cluster shifts and spreading cells inside overloaded regions with minimum-cost flow displacements. Final refinement optimizes on the evaluation grid.
On 24 designs from ISPD2005, ISPD2011, and DAC2012, with one parameter set and an overflow bound of 0.1, CEPlace reduces the HPWL at the end of GP by an average of 1.53\%, 2.10\%, and 2.53\% across designs in the three suites, respectively, relative to DREAMPlace 4.1 and achieves the lowest HPWL among the five evaluated methods on 15 designs. Notably, on the four designs with over $10^6$ movable cells, the reduction averages 3.75\%.
\end{abstract}


\section{Introduction}
\label{sec:intro}

Placement is a fundamental step in very large-scale integration (VLSI) physical design. It determines the locations of standard cells on the layout, and its quality is closely related to the power, performance, and area (PPA) of the circuit~\cite{lin2021dreamplace,liu2024xplace}. 
Global placement (GP) minimizes the half-perimeter wirelength (HPWL) of the nets and relaxes the non-overlapping requirement among cells into density constraints on a grid~\cite{lu2015eplace,liu2024xplace}. 
With modern integrated circuits containing millions of standard cells, the placer must reduce wirelength while spreading cells out of congested regions~\cite{liu2024xplace}.

\begin{table*}[!t]
\centering
\caption{Requirements under the exact objective, existing component prototypes, and the approach of CEPlace}
\label{tab:prior}
\footnotesize
\begin{tabular}{@{}p{0.2\textwidth}p{0.24\textwidth}p{0.22\textwidth}p{0.28\textwidth}@{}}
\toprule
Requirement & Source in smooth methods & Component prototype & CEPlace \\
\midrule
Wirelength direction for interior pins & WA and LSE gradients not restricted to extreme pins~\cite{hsu2013wa,kahng2005aplace,chen2008ntuplace3} & Anchors with pseudo-nets~\cite{kim2012simpl,kim2012complx,lin2013polar} & Multi-step rearrangement within anchor boxes \\
Spreading direction inside overloaded regions & Electrostatic field~\cite{lu2015eplace} & Flow-based capacity assignment~\cite{brenner2005transport,struzyna2011flow,agnihotri2007vaastu} & MCF displacement field applied as a soft step \\
Correction of large-scale misplacement & Whole-chip electrostatic field; initial placement~\cite{liu2024gift,chen2023sso} & Multilevel coarsening and uncoarsening~\cite{zhu2015nonsmooth,chen2008ntuplace3}; learned cluster or initial positions~\cite{lee2025chipdiffusion,hou2025transplace} & Macro-aware cluster position prediction; two-level cluster shifts optimized jointly with cell coordinates \\
Separation of wirelength and overflow & Density weight increased over the iterations~\cite{lu2015eplace,lin2019dreamplace} & Alternation of wirelength optimization and spreading~\cite{kim2012simpl,kim2012complx,chen2020epist} & Collapse step without the density term \\
\bottomrule
\end{tabular}
\end{table*}

Analytical placement is usually divided into quadratic placement and nonlinear placement~\cite{lin2021dreamplace,zhu2015nonsmooth}, both of which use smooth functions to approximate HPWL. 
Quadratic placement formulates wirelength as a quadratic objective~\cite{viswanathan2007fastplace3} and handles overlap removal separately, employing techniques such as density-based spreading forces~\cite{spindler2008kraftwerk2}, anchor points derived from approximate legalization~\cite{kim2012simpl,kim2012complx,lin2013polar}, and transportation, network-flow, and minimum-cost-flow formulations that assign cells to capacity-feasible regions~\cite{brenner2005transport,brenner2008bonnplace,struzyna2011flow,agnihotri2007vaastu}. 
Nonlinear placement approximates wirelength via smooth models such as Log-Sum-Exp (LSE)~\cite{chen2008ntuplace3,kahng2005aplace} or Weighted-Average (WA)~\cite{hsu2013wa,lu2015eplace}, and models density penalties using bell-shaped functions~\cite{chen2008ntuplace3,kahng2005aplace} or electrostatic models~\cite{lu2013fftpl,lu2015eplace,lu2015eplacems,cheng2019replace}, uniting both terms into an unconstrained penalty objective for joint optimization; DREAMPlace~\cite{lin2019dreamplace,lin2021dreamplace} and Xplace~\cite{liu2022xplace,liu2024xplace} implement this framework on GPUs. 
Subsequent works have explored improved wirelength models~\cite{liao2023moreau,chen2014excessive}, initial placement~\cite{liu2024gift,chen2023sso}, and hyperparameter tuning and learning-rate scheduling~\cite{chen2025hyperplace,lu2026dacdmp,evostage2026,lu2026pcpo}, but they still optimize smooth surrogates. 
Smooth surrogates have an approximation error with respect to HPWL~\cite{nesterov2005smooth}; for the LSE model, a large smoothing parameter gives a large approximation error, whereas limited numerical precision prevents it from being made too small~\cite{zhu2015nonsmooth}.

Nonsmooth placement approaches avoid this approximation by directly adopting the exact HPWL as the wirelength objective, and differ in how they handle cell overlap or density. 
Zhu et al.~\cite{zhu2015nonsmooth} penalize the sum of squared excesses of cell overlap area over the target capacity of each bin and solve the problem with a conjugate subgradient method in a multilevel framework. 
Yue et al.~\cite{yue2026stochastic} instead use piecewise-linear penalty functions between pairs of cells and update the wirelength and penalty terms separately with a stochastic batch splitting method. 
He et al.~\cite{he2026padm} formulate the non-overlapping requirement as pairwise equality constraints and solve them with a proximal alternating direction method (PADM). 
We study the joint optimization of the exact HPWL and the linear total overflow on a grid, where the linear total overflow is the total area exceeding the target capacity over all bins divided by the total area of movable cells.

These nonlinear models provide differentiability and also organize the interactions among cells: the gradient of a smooth wirelength model is usually distributed over more pins, and the electrostatic field is determined by the density distribution of the whole chip. 
Directly optimizing the two exact metrics raises two difficulties.

The first difficulty is that the exact metrics give too few update directions. For any given net, the subgradient contributions of HPWL concentrate on the extreme pins in each coordinate direction, and pins strictly between the extremes receive no update direction from that net.
Under the linear total overflow model, when cells move inside connected overloaded regions, they merely shift area between overloaded bins and leave the total overflow unchanged, forming an overflow plateau that offers no spreading direction.
Local updates along these directions also rarely correct large-scale misplacement, such as a large group of cells placed on the wrong side of a macro.

The second difficulty is that wirelength and overflow hold each other back when they are optimized together. Wirelength-driven rearrangement contracts cells toward the interiors of nets and raises the overflow, so the overflow term resists it.
Table~\ref{tab:prior} summarizes the requirements arising from these difficulties and how smooth methods, existing component prototypes, and CEPlace address them.

To address these challenges, we propose CEPlace (Collapse--Expand Placement), a nonsmooth GP framework that directly optimizes the exact HPWL and the linear total overflow on the grid used at each stage. 
The main contributions of this work are summarized as follows:
\begin{enumerate}

\item We design a macro-aware cluster position prediction method to correct large-scale misplacement that local updates rarely correct. After hypergraph recursive bisection, a graph Transformer classifies each cluster into a coarse region and regresses its offset within the region, and we use the predicted cluster positions to construct the starting placement for the subsequent nonsmooth optimization.

\item We propose the Collapse--Expand alternating optimization, which supplies the update directions that the exact metrics lack. The Collapse step temporarily removes the density term and rearranges cells along the exact HPWL subgradient within geometrically shrinking anchor boxes, which extends the wirelength direction to interior pins without resistance from the overflow term. The Expand step jointly optimizes wirelength and overflow, wherein two level cluster shifts move groups of cells collectively and minimum-cost flow (MCF) spreading supplies spreading directions inside overloaded regions.

\item Across 24 benchmark designs from ISPD2005, ISPD2011, and DAC2012, under an overflow bound of 0.10, CEPlace reduces the per-design average HPWL by 1.53\%, 2.10\%, and 2.53\%, respectively, relative to DREAMPlace 4.1.
\end{enumerate}

\section{Problem Formulation}
\label{sec:background}
\label{sec:problem}

Let $\Cell$ denote the set of movable cells ($|\Cell| = n$), and $\Net$ denote the set of nets. For each cell $i \in \Cell$, its width, height, and area are denoted by $w_i$, $h_i$, and $a_i$, respectively. A placement is represented by the center coordinates of all movable cells, denoted by $\x = (\x_1, \dots, \x_n) \in \R^{2n}$, where $\x_i = (x_i, y_i)$ represents the coordinates of the center of cell $i$. Each cell must lie entirely within the core region $\core$; we denote the set of placements satisfying this condition by $\core'$.

The exact half-perimeter wirelength (HPWL) is defined as
\begin{equation}
\HPWL(\x) = \sum_{e \in \Net} \omega_e \Big( \max_{p \in e} x_p - \min_{p \in e} x_p + \max_{p \in e} y_p - \min_{p \in e} y_p \Big),
\label{eq:hpwl}
\end{equation}
where $p$ indexes the pins of net $e$, and $\omega_e \ge 0$ denotes the weight of net $e$. The coordinate of pin $p$ is denoted by $(x_p, y_p)$: a pin on a movable cell is located at the cell center plus a fixed offset, and a pin on a fixed object (such as a macro or an I/O pad) has a constant coordinate.

Placement density is evaluated over a uniform $m \times m$ grid $\mathcal{B}_m$ partitioned across the core region $\core$, where each grid bin $b \in \mathcal{B}_m$ has width $w_b$, height $h_b$, and area $A_b = w_b h_b$. Consistent with the overflow evaluation protocol of DREAMPlace, any cell with width less than $\sqrt{2} w_b$ or height less than $\sqrt{2} h_b$ is expanded along that dimension to $\sqrt{2} w_b$ or $\sqrt{2} h_b$, respectively, with its density proportionally scaled down to preserve its area. Denoting the expanded rectangle of cell $i$ by $\hat R_i(\x)$ with dimensions $\hat w_i \times \hat h_i$, the density $\rho_b(\x)$ of bin $b$ and the linear total overflow $\OF_m(\x)$ are
\begin{align}
\rho_b(\x) &= \frac{1}{A_b} \sum_{i \in \Cell} \frac{a_i}{\hat w_i \hat h_i} \big| \hat R_i(\x) \cap b \big|, \\
\OF_m(\x) &= \frac{\sum_{b \in \mathcal{B}_m} \max\big( \rho_b(\x) - \rho_{t,b},\ 0 \big) A_b}{\sum_{i \in \Cell} a_i},
\label{eq:of}
\end{align}
where $\rho_{t,b} = \rho_t \big(1 - \min(\Phi_b / A_b,\, 1)\big)$ represents the effective target density of bin $b$ after deducting the area occupied by fixed objects, $\rho_t \in (0, 1]$ is the target density, and $\Phi_b$ denotes the total overlap area between fixed objects and bin $b$.

We formulate the global placement problem with an overflow bound as
\begin{equation}
\min_{\x \in \core'} \ \HPWL(\x) \quad \text{s.t.} \quad \OF_{m_{\mathrm{DP}}}(\x) \le \tau,
\label{eq:problem}
\end{equation}
where $m_{\mathrm{DP}}$ is the number of bins per side of the evaluation grid, set to the grid used by DREAMPlace on that design, and $\tau$ is the overflow bound.

\section{CEPlace}
\label{sec:method}

\subsection{Overview}
\label{sec:overview}

\begin{figure*}[!t]
\centering
\includegraphics[width=\textwidth]{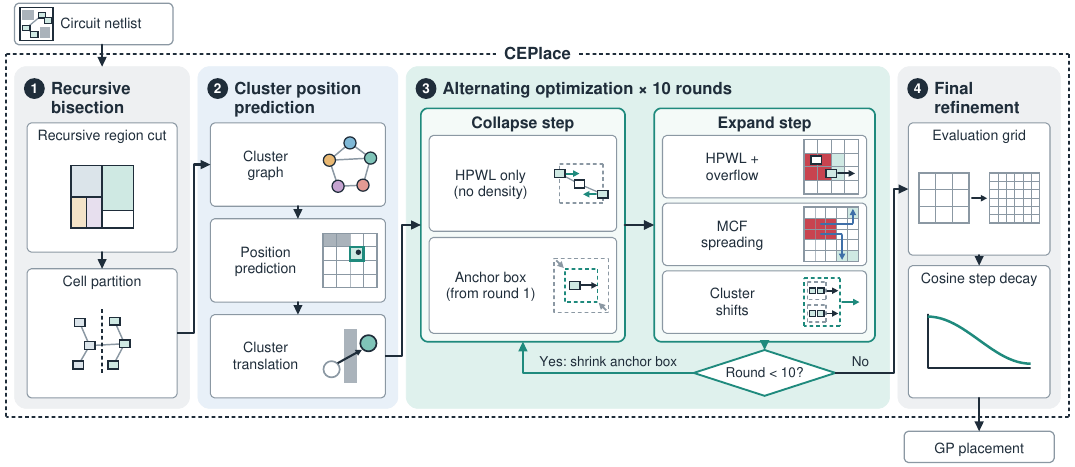}
\caption{Flow of CEPlace. All small panels are schematic, red bins indicate overload, and gray blocks indicate macros.}
\label{fig:pipeline}
\end{figure*}

Fig.~\ref{fig:pipeline} and Algorithm~\ref{alg:main} show the complete flow of CEPlace. The inputs are the netlist, the fixed objects, and the $m_{\mathrm{DP}}\times m_{\mathrm{DP}}$ evaluation grid, and the output is the placement at the end of GP.
The flow consists of the following four parts:
\begin{enumerate}
\item \textbf{Recursive bisection} (Section~\ref{sec:bisect}): recursive bisection produces an initial placement in which cells are reasonably grouped.
\item \textbf{Cluster position prediction} (Section~\ref{sec:cluster-pred}): to correct large-scale misplacement, each of the 512 clusters is shifted as a whole to the position predicted by a model.
\item \textbf{Alternating optimization} (Section~\ref{sec:alternating}): the Collapse step and the Expand step alternate for 10 rounds. The Collapse step addresses the property that the wirelength subgradient acts only on extreme pins: it temporarily removes the density term and performs multiple wirelength-driven rearrangement steps along the HPWL subgradient. The Expand step jointly optimizes the exact HPWL and the linear total overflow on a $512\times512$ grid. Two-level cluster shifts aggregate the derivative contributions within each cluster into a collective motion that moves misplaced groups of cells over long distances, and MCF spreading supplies spreading directions inside overloaded regions.
\item \textbf{Final refinement} (Section~\ref{sec:refine}): CEPlace switches to the evaluation grid, continues the joint optimization with all remaining updates, and outputs the iterate with the shortest wirelength among those that satisfy the overflow constraint.
\end{enumerate}

The optimization in CEPlace uses only the exact quantities: the wirelength term is always the HPWL in \eqref{eq:hpwl}, and the density term is always the overflow in \eqref{eq:of} evaluated on the grid of the current stage. The continuous optimization uses Adam updates, whose direction is given by the subgradient of HPWL and the derivative of the overflow term obtained by automatic differentiation; MCF spreading applies non-local displacements separately.

\begin{algorithm}[!t]
\caption{Optimization stages of CEPlace}
\label{alg:main}
\begin{algorithmic}[1]
\Require Initial placement $\x^{(0)}$ (from recursive bisection and cluster position prediction), update budget $T$, overflow target $\tau_{\mathrm{CE}}$ of the alternating optimization stage, final overflow bound $\tau$, $m_{\mathrm{DP}}\times m_{\mathrm{DP}}$ evaluation grid
\Ensure Placement $\x^\star$
\State $\lambda \gets \lambda_0$, $n_u \gets 0$ \Comment{$n_u$ is the number of updates used}
\For{$k = 0, \dots, K-1$} \Comment{Alternating optimization on the $512\times512$ grid}
  \State Collapse step: update for $S_k$ steps by \eqref{eq:collapse} (no anchor box in round 0)
  \State If $k = 0$: $H_0 \gets \HPWL(\x)$
  \For{$j = 0, \dots, S_E - 1$} \Comment{Expand step}
    \State If $j$ is a control step: record the shortest-wirelength placement that satisfies $\OF_{512} \le (1+\epsilon)\tau_{\mathrm{CE}}$; if $j > 0$, update $\lambda$ by \eqref{eq:ctrl}
    \State Adam update of $(\x, \mathbf{t}^{(1)}, \mathbf{t}^{(2)})$ to minimize \eqref{eq:joint}
    \State If $j \in \mathcal{J}$: apply MCF spreading \Comment{Section~\ref{sec:mcf}}
  \EndFor
  \State Record the last iterate once more; $\x^{(k+1)} \gets$ the best placement recorded in this round (the last iterate if none is recorded)
  \State $n_u \gets n_u +$ the numbers of Collapse step updates, Expand step updates, and MCF spreading operations in this round
\EndFor
\State Final refinement: update for $T - n_u$ steps by \eqref{eq:joint} on the $m_{\mathrm{DP}}$ grid with target $\tau/1.05$, without MCF spreading or cluster shifts \Comment{Section~\ref{sec:refine}}
\State Return the shortest-wirelength placement among those at control steps with $\OF_{m_{\mathrm{DP}}} \le (1+\epsilon_f)\tau/1.05$; if there is none, return the last iterate
\end{algorithmic}
\end{algorithm}

\subsection{Recursive Bisection Initialization}
\label{sec:bisect}

We partition the placeable region recursively in a top-down manner~\cite{caldwell2000capo}. Each cut splits the current rectangle along its longer side into two parts with equal free capacity, and the hypergraph partitioner Mt-KaHyPar~\cite{gottesburen2024mtkahypar} then assigns the cells in the region to the two sides, with the cell-area limit of each side set by its free capacity. During partitioning, terminal propagation~\cite{dunlop1985terminal} projects the already placed objects outside the region onto the two sides as virtual vertices, which guides the side to which each cell is assigned. Partitioning stops when a region contains few enough cells, and the cells in each leaf are scattered according to its free capacity. To leave room for the subsequent spreading, the starting placement uses only a central region of the core, whose inset is determined by an upper limit on the average occupancy. The leaf blocks of bisection also serve as the groups of the second-level cluster shifts in the Expand step (Section~\ref{sec:expand}).

\subsection{Cluster Position Prediction}
\label{sec:cluster-pred}

The bisection-based starting placement groups cells well locally, but large groups of cells are often placed on the wrong side of a macro.
We partition the netlist into 512 clusters with Mt-KaHyPar and build a cluster graph whose vertices are the clusters. Let $\mathcal{C}_e$ denote the set of clusters touched by net $e$. When $2 \le |\mathcal{C}_e| \le \Gamma$, an edge is added between every pair of clusters in $\mathcal{C}_e$, and the weight of the edge between clusters $c$ and $c'$ is
\begin{equation}
\label{eq:cluster-graph}
\bar\omega_{cc'} = \sum_{e:\, c,c' \in \mathcal{C}_e} \frac{\omega_e}{|\mathcal{C}_e| - 1}.
\end{equation}
A net that touches more than $\Gamma$ clusters adds no edges and contributes only to the inter-cluster features of the vertices.
The features of each cluster include its size, pin and net statistics, distances to macros, local and global free capacity, and its position in the bisection-based starting placement (Section~\ref{app:training} of the supplementary material).

The encoder is a recurrent sparse graph Transformer~\cite{vaswani2017attention}. A two-layer perceptron maps the input features to the initial embeddings, and the same attention block is then applied $N_{\mathrm{rep}}$ times. Attention is computed only among the neighbors $\mathcal{N}(c)$ of each cluster in the cluster graph, with the logarithm of the edge weight as a bias:
\begin{equation}
\label{eq:cluster-attn}
\alpha_{cc'} = \operatorname{softmax}_{c' \in \mathcal{N}(c)}\big(\mathbf{q}_c^{\top}\mathbf{k}_{c'}/\sqrt{d_h} + \log \bar\omega_{cc'}\big),
\end{equation}
where $\mathbf{q}_c$ and $\mathbf{k}_{c'}$ are the query and the key, and $d_h$ is the hidden dimension.

The position is predicted in two steps. The core is divided evenly into $G \times G$ regions. The embedding $\mathbf{r}_\kappa$ of region $\kappa$ encodes geometric quantities such as the region center, the free fraction outside macros, the free fraction of its neighborhood, and the distance to the core boundary. Regions whose free fraction is below $\nu$ are masked out, and the remaining regions form the set $\mathcal{V}$. The region scores and the decoded position of cluster $c$ are
\begin{equation}
\label{eq:cluster-decode}
\begin{aligned}
e_{c\kappa} &= (\mathbf{W}_{\mathrm{q}}\mathbf{z}_c)^{\top}\mathbf{r}_\kappa / \sqrt{d_h}, \qquad \hat\kappa_c = \arg\max_{\kappa \in \mathcal{V}} e_{c\kappa},\\
\hat{\mathbf{y}}_c &= \mathbf{o}_{\hat\kappa_c} + \big(\operatorname{sigmoid}(\boldsymbol{\delta}_c) - \tfrac12\big)/G,
\end{aligned}
\end{equation}
where $\mathbf{z}_c$ is the output of the encoder, $\mathbf{o}_\kappa$ is the center of region $\kappa$, $\boldsymbol{\delta}_c$ is given by the offset head from $[\mathbf{z}_c, \mathbf{r}_{\hat\kappa_c}]$, and coordinates are normalized to $[0,1]$ by the core size.
Region classification makes each model explicitly choose one side of a macro; the optimum of direct regression is the conditional mean, which may fall inside the macro.

The training label $\mathbf{y}_c$ is the area-weighted center of the cells of the cluster in the DREAMPlace placement of another chip. The loss of each cluster is
\begin{equation}
\label{eq:cluster-loss}
\mathcal{L}_c = -\sum_{\kappa \in \mathcal{V}} q_{c\kappa} \log p_{c\kappa} + \tfrac12 \big\| G\big(\hat{\mathbf{y}}_c^{(\kappa^\ast_c)} - \mathbf{y}_c\big) \big\|_2^2,
\end{equation}
where $p_{c\kappa} = \exp(e_{c\kappa}) / \sum_{\kappa' \in \mathcal{V}} \exp(e_{c\kappa'})$. The soft label $q_{c\kappa} \propto \exp\!\big(-G^2\|\mathbf{o}_\kappa - \mathbf{y}_c\|^2 / (2\sigma_q^2)\big)$ is centered at the label position with a standard deviation of $\sigma_q$ region widths and is normalized over $\mathcal{V}$. Here, $\kappa^\ast_c$ is the region containing $\mathbf{y}_c$, $\hat{\mathbf{y}}_c^{(\kappa^\ast_c)}$ is the position decoded within this region, and the regression term is measured in units of the region width. The training loss is the average over all clusters plus the loss of an auxiliary split head; Section~\ref{app:training} of the supplementary material describes the split head, the training data, and the training configuration. The chip under test is excluded from the training set of its models (Section~\ref{sec:setup}).

At inference, the predicted position is the average of the predictions of $M$ models trained on the same data with different random seeds; as in deep ensembles~\cite{lakshminarayanan2017simple}, the models differ through random initialization and the random order of training data, and averaging their predictions reduces the variance. Each cluster is then shifted as a whole so that its area-weighted center lies at this position, and the cell coordinates are finally clipped back into the core. Table~\ref{tab:params} in the supplementary material lists the values of $\Gamma$, $N_{\mathrm{rep}}$, $d_h$, $G$, $\nu$, $\sigma_q$, and $M$.

Unlike ChipDiffusion~\cite{lee2025chipdiffusion}, which generates the positions of macros and cell clusters, and TransPlace~\cite{hou2025transplace}, which learns the positions of individual cells, cluster position prediction predicts only the positions of 512 clusters around fixed macros and leaves individual cells to the nonsmooth optimization.

\subsection{Alternating Optimization}
\label{sec:alternating}

The alternating optimization runs for $K$ rounds. Each round first performs the Collapse step and then the Expand step, and the output of the Expand step serves as the starting point of the next round; MCF spreading is applied in the first half of the Expand step. 

\begin{figure}[!t]
\centering
\includegraphics[width=\columnwidth]{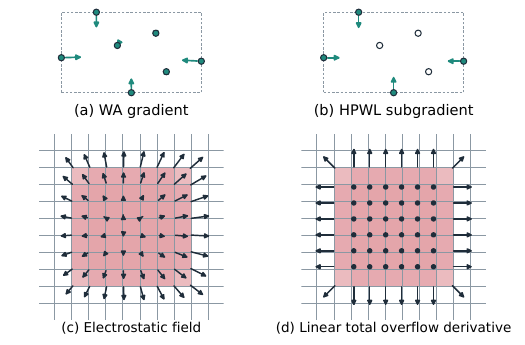}
\caption{Update directions given by smooth models and exact metrics (schematic placement; arrows are normalized separately in each panel). (a), (b) Negative WA gradient and negative HPWL subgradient on the same net; hollow dots mark pins without an update direction. (c), (d) Electrostatic force and negative derivative of the linear total overflow on the cells in the same overloaded region (red); black dots mark cells with zero derivative.}
\label{fig:smooth-exact}
\end{figure}

\subsubsection{Collapse Step}
\label{sec:collapse}

The subgradient of the exact HPWL acts only on the extreme pins of each net (whereas the gradient of the WA model~\cite{hsu2013wa,lu2015eplace} is not restricted to the extreme pins; Fig.~\ref{fig:smooth-exact}(a), (b)). An interior pin receives the direction of this net only after the extreme pins move inward and the interior pin itself becomes a new extreme, so the wirelength direction takes multiple updates to reach the interior of a net. During joint optimization, the overflow term and the controller keep the placement near the overflow target, which suppresses this multi-step contraction because it raises the overflow. Therefore, the Collapse step temporarily removes the density term and rearranges cells within an anchor box to change their relative positions. In round $k$, it addresses the wirelength problem
\begin{equation}
\min_{\x} \ \HPWL(\x) \quad \text{s.t.} \quad \x \in \core' \cap \mathcal{A}_k,
\label{eq:collapse}
\end{equation}
where $\mathcal{A}_k = \{\x : \|\x - \x^{(k)}\|_\infty \le r_k\}$ is the anchor box centered at the starting point $\x^{(k)}$ of round $k$, and $\core'$ is the set of placements in which every cell lies entirely within the core (Section~\ref{sec:problem}).

The Collapse step updates the cell coordinates with Adam~\cite{kingma2015adam} along the HPWL subgradient for $S_k$ steps in round $k$, and Adam is reinitialized at each entry; after each step, the coordinates are clipped coordinate-wise back into $\core' \cap \mathcal{A}_k$.
Round 0 uses no anchor box and a large $S_0$; the later rounds use a small $S_k$, and the anchor-box radius $r_k$ (in units of the core side length) shrinks geometrically: the early rounds allow cells to move over large distances to adjust their relative positions, and the later rounds make only local corrections.
The step size of the Collapse step is about 17 times that of the Expand step (Table~\ref{tab:params} in the supplementary material). Such a step size can be used because the Collapse step does not need to keep the overflow low: the subsequent Expand step spreads the cells again, and from round 1 the anchor box bounds the displacement of each cell. Each update then moves the extreme pins farther, so the wirelength direction reaches interior pins in fewer updates.
This rearrangement contracts cells toward the interiors of nets and increases the overflow.
The anchors of ComPLx~\cite{kim2012complx} come from a feasibility projection and pull cells through pseudo-nets; the anchor box of CEPlace is centered at the starting point of the current round, only limits the maximum displacement of the rearrangement, and does not require its center to be feasible.

\subsubsection{Expand Step}
\label{sec:expand}

The Expand step expands the placement to near the overflow target while continuing to reduce wirelength.
The Expand step minimizes, on the $512\times512$ grid,
\begin{equation}
J(\x) = \HPWL(\x)/H_0 + \lambda \cdot \OF_{512}(\x).
\label{eq:joint}
\end{equation}
Here, $H_0$ is the HPWL at the end of the Collapse step in round 0, and $\OF_{512}$ is \eqref{eq:of} evaluated on the $512\times512$ grid. We compute $\rho_b$ exactly on the GPU with scatter-add and differentiate it with automatic differentiation; $\OF_{512}$ is differentiable almost everywhere, and at non-differentiable points we directly use the value given by automatic differentiation.
Each round performs $S_E$ Adam steps, and Adam is reinitialized at each entry.

The weight $\lambda$ is adjusted every few steps (called control steps) by the multiplicative rule
\begin{equation}
\lambda \leftarrow \clip\!\Big( \lambda \cdot \exp\!\big( \eta (\OF_{512} - \tau_{\mathrm{CE}})/\tau_{\mathrm{CE}} \big),\ \lambda_{\min},\ \lambda_{\max} \Big),
\label{eq:ctrl}
\end{equation}
where $\tau_{\mathrm{CE}}$ is the overflow target of the alternating optimization stage, $\eta$ controls the adjustment speed, and $\lambda_{\min}$ and $\lambda_{\max}$ are the lower and upper bounds of the weight; $\lambda$ starts from $\lambda_0$ and carries over between rounds.
The controller steers the overflow toward $\tau_{\mathrm{CE}}$ instead of pushing it to zero, which leaves the remaining density slack to wirelength.

Cluster shifts move groups of cells over long distances, which the updates of single cells rarely achieve. A single cell receives a wirelength direction only from the nets in which it lies at an extreme; cluster shifts aggregate the derivative contributions of the cells in a cluster into a collective motion, which moves the whole cluster along the direction of the resultant force.
The cell coordinates $\x$ and the translation variables $\mathbf{t}^{(1)}, \mathbf{t}^{(2)}$ of the two cluster levels are all Adam parameters.
Let $\pi_1(i)$ denote the 512-way cluster that contains cell $i$, and $\pi_2(i)$ the recursive-bisection leaf block that contains it. The gradient of $\mathbf{t}^{(1)}_c$ is the sum of the gradients of the cells in cluster $c$, and likewise for $\mathbf{t}^{(2)}$; each level has its own learning-rate multiplier.
In each step, Adam first updates $\x$ and the translation variables simultaneously; the increments of the translation variables are then added to the cells in the corresponding clusters, i.e., $\x_i \leftarrow \x_i + \Delta\mathbf{t}^{(1)}_{\pi_1(i)} + \Delta\mathbf{t}^{(2)}_{\pi_2(i)}$; finally, $\x$ is clipped coordinate-wise back into $\core'$; clipping acts only on $\x$, and the translation variables and their Adam states are reset to zero at the start of each round.

The controller makes the wirelength and overflow of the Expand step oscillate, so the last iterate is not necessarily the best.
We check the overflow at every control step and at the last iterate, and keep the shortest-wirelength iterate among those whose overflow does not exceed $(1+\epsilon)\tau_{\mathrm{CE}}$ as the output of the round; if no iterate in the round satisfies this condition, the last iterate is output.

\subsubsection{MCF Spreading}
\label{sec:mcf}

In smooth placers, long-range spreading comes from the electrostatic field, which is generally nonzero also inside overloaded regions~\cite{lu2015eplace} (Fig.~\ref{fig:smooth-exact}(c)). Without the electrostatic model, the derivative of the overflow term in \eqref{eq:joint} is zero inside connected overloaded regions and cannot push out the cells inside a large region of full bins.

Let $\mathcal{O}(\x) = \{ b : \rho_b(\x) > \rho_{t,b} \}$ denote the set of overloaded bins. At positions where all relevant overlap areas are differentiable and all $\rho_b \ne \rho_{t,b}$,
\begin{equation}
\frac{\partial \OF_m}{\partial x_i} = \frac{1}{\sum_j a_j} \sum_{b \in \mathcal{O}(\x)} A_b \frac{\partial \rho_b}{\partial x_i};
\label{eq:of-grad}
\end{equation}
if the expanded rectangle $\hat R_i$ of a cell stays entirely within strictly overloaded bins over a neighborhood of its position, moving the cell only transfers area among overloaded bins, the terms in \eqref{eq:of-grad} sum to zero, and the total overflow stays unchanged (Fig.~\ref{fig:smooth-exact}(d)); a cell whose expanded rectangle $\hat R_i$ covers both overloaded and non-overloaded bins may receive a nonzero spreading direction.

MCF spreading uses a minimum-cost flow on a coarse grid to supply spreading directions inside overloaded regions.
We first aggregate the bins of the $512^2$ grid into $L\times L$ coarse blocks $\ell$ and obtain, for each block, the movable area $U_\ell = \sum_{b \in \ell} \rho_b A_b$, the capacity $C_\ell = \sum_{b \in \ell} \rho_{t,b} A_b$, the excess $s_\ell = \max(U_\ell - C_\ell, 0)$, and the slack $f_\ell = \max(C_\ell - U_\ell, 0)$.
Blocks covered by macros have small capacity, so they naturally become overload sources or receive no area.
We then solve a minimum-cost flow on the 4-neighbor grid graph of the coarse blocks: each overloaded block has a supply $s_\ell$; each edge between adjacent blocks has cost 1 and unlimited capacity; each block with slack connects to a sink through an edge of capacity $f_\ell$ and cost 0, and the demand of the sink is $\sum_\ell s_\ell$.
This is a Beckmann-type formulation, with capacities on the edges to the sink, of the discrete optimal transport ($W_1$) problem under the Manhattan distance~\cite{peyre2019cot}.
We solve this problem to exact optimality and obtain from the optimal flow, for each source block $\ell$, the average displacement $\mathbf{v}_\ell$ of the area it sends out (the destination block center minus the source block center, weighted by area, in units of the core side length) and the fraction $\phi_\ell$ of its area that must move out, which gives the displacement field $\mathbf{d}_\ell = \phi_\ell \mathbf{v}_\ell$ defined at block centers. To solve it, we scale the areas by a fixed factor into integers and compute an exact optimal solution with the minimum-cost flow solver of OR-Tools~\cite{ortools}; if the total excess exceeds the total slack (which may occur when the target density is below 1), the supplies of all blocks are first scaled down by a common factor. The edges with positive flow in an optimal flow contain no cycle, so following a topological order we split the area entering each block among its outgoing edges in proportion to their flows, which tells where the area of each source block is absorbed and yields $\mathbf{v}_\ell$; $\phi_\ell$ is the ratio of the scaled supply to $U_\ell$.
Each cell bilinearly interpolates $\mathbf{d}$ at its coordinates and takes the soft step $\x \leftarrow \x + \beta\, \mathbf{d}(\x)$, where $\beta$ is the step size, and is then clipped back into $\core'$.
MCF spreading is performed only after several fixed steps in the first half of the Expand step, and we denote the set of these steps by $\mathcal{J}$; after the displacement is applied, the optimization continues to update by \eqref{eq:joint}.
Flow-based methods~\cite{struzyna2011flow,agnihotri2007vaastu} assign cells or clusters to regions within capacity; MCF spreading builds a soft step only from the area-weighted average displacement of the flow.

\subsection{Final Refinement}
\label{sec:refine}

After the $K$ rounds, Final refinement starts from the output of the last round, switches to the $m_{\mathrm{DP}}\times m_{\mathrm{DP}}$ evaluation grid, following the coarse-to-fine density grids of earlier placers~\cite{kahng2005aplace,chen2008ntuplace3,zhu2015nonsmooth,kim2012simpl,kim2012complx}, and performs all remaining updates with objective~\eqref{eq:joint} (with the grid replaced by $m_{\mathrm{DP}}$). The number of updates accumulates the steps of the Collapse step and the Expand step, and each MCF spreading also counts as one update.
This stage applies neither MCF spreading nor cluster shifts; $\lambda$ carries over from the last round, and $\x$ is likewise clipped back into $\core'$ after each step.
The overflow target is $\tau/1.05$, which leaves a margin; the step size is scaled with the grid to $1.2\times10^{-3}\cdot 512/m_{\mathrm{DP}}$ as in~\cite{chen2008ntuplace3,zhu2015nonsmooth} and decays to 5\% of its initial value under a cosine schedule.
The final output is the shortest-wirelength iterate among the recorded iterates (at the control steps, every 10 steps) that satisfy $\OF_{m_{\mathrm{DP}}} \le (1+\epsilon_f)\tau/1.05$; if there is no such iterate, the last iterate is returned.

\subsection{Computational Complexity}
\label{sec:complexity}
Let $P$ denote the total number of pins. Each update of the Collapse step costs $O(P + n)$. The Expand step and Final refinement additionally compute the overflow and its derivatives on the $m \times m$ grid; since the expanded rectangle of a standard cell covers at most $3\times3$ bins, each update costs $O(P + n + m^2)$. The flow network of MCF spreading has only $O(L^2)$ nodes and edges, independent of the design size, and it is solved $K|\mathcal{J}|$ times in total. The total cost of the optimization stage is therefore $O\big(T(P + n + m'^2)\big)$, where $m' = \max(512, m_{\mathrm{DP}})$.

\section{Experiments}
\label{sec:exp}

This section first describes the experimental setup (Section~\ref{sec:setup}), then reports the wirelength, scalability, runtime, and same-budget comparison on the three benchmark suites (Section~\ref{sec:exp-main}), and finally analyzes the role of each component through ablation and parameter sensitivity studies (Section~\ref{sec:exp-ablation}).

\subsection{Experimental Setup}
\label{sec:setup}

We evaluate on three benchmark suites: the 8 designs of ISPD2005~\cite{nam2005ispd}, and 8 superblue designs each from ISPD2011~\cite{viswanathan2011ispd} and DAC2012~\cite{viswanathan2012dac} (for DAC2012, only the designs that do not overlap with ISPD2011 are used). The target density is 1.0 for ISPD2005 and 0.9 for ISPD2011 and DAC2012, following the DAC2012 configuration. Table~\ref{tab:bench} lists the size of each design: the number of movable cells ranges from $2.1\times10^5$ to $2.2\times10^6$, and the ISPD2011 and DAC2012 designs additionally contain $1.5\times10^4$ to $2.9\times10^5$ fixed objects.

\begin{table}[!t]
\centering
\caption{Size of the designs in the three benchmark suites; k denotes $10^3$. Fixed objects include fixed macros, fixed cells, and I/Os; $m_{\mathrm{DP}}$ is the side length of the evaluation grid.}
\label{tab:bench}
\footnotesize
\begin{tabular}{@{}llrrrrr@{}}
\toprule
Suite & Design & \begin{tabular}[b]{@{}r@{}}\#Movable\\cells\end{tabular} & \begin{tabular}[b]{@{}r@{}}\#Fixed\\objects\end{tabular} & \#Nets & \#Pins & $m_{\mathrm{DP}}$ \\
\midrule
\multirow{8}{*}{ISPD2005} & adaptec1 & 211k & 543 & 221k & 944k & 512 \\
 & adaptec2 & 254k & 566 & 266k & 1069k & 1024 \\
 & adaptec3 & 451k & 723 & 467k & 1875k & 1024 \\
 & adaptec4 & 495k & 1k & 516k & 1912k & 1024 \\
 & bigblue1 & 278k & 560 & 284k & 1145k & 512 \\
 & bigblue2 & 535k & 23k & 577k & 2122k & 1024 \\
 & bigblue3 & 1096k & 1k & 1123k & 3833k & 2048 \\
 & bigblue4 & 2169k & 8k & 2230k & 8900k & 2048 \\
\midrule
\multirow{8}{*}{ISPD2011} & superblue1 & 765k & 82k & 823k & 2861k & 1024 \\
 & superblue2 & 921k & 93k & 991k & 3228k & 1024 \\
 & superblue4 & 521k & 79k & 568k & 1884k & 1024 \\
 & superblue5 & 677k & 95k & 787k & 2500k & 1024 \\
 & superblue10 & 915k & 214k & 1086k & 3666k & 1024 \\
 & superblue12 & 1278k & 15k & 1293k & 4774k & 1024 \\
 & superblue15 & 830k & 294k & 1080k & 3817k & 1024 \\
 & superblue18 & 442k & 41k & 469k & 1864k & 1024 \\
\midrule
\multirow{8}{*}{DAC2012} & superblue3 & 833k & 87k & 898k & 3111k & 1024 \\
 & superblue6 & 919k & 95k & 1007k & 3401k & 1024 \\
 & superblue7 & 1272k & 93k & 1340k & 4935k & 1024 \\
 & superblue9 & 789k & 58k & 834k & 2899k & 1024 \\
 & superblue11 & 860k & 95k & 936k & 3072k & 1024 \\
 & superblue14 & 568k & 67k & 620k & 2050k & 1024 \\
 & superblue16 & 680k & 18k & 697k & 2281k & 1024 \\
 & superblue19 & 506k & 17k & 512k & 1714k & 1024 \\
\bottomrule
\end{tabular}

\end{table}

We compare with the following four placers.
\begin{enumerate}
\item DP: DREAMPlace 4.1.0~\cite{lin2021dreamplace}. It formulates analytical placement as a neural network training problem, implements it on GPUs with a deep learning framework, and uses the Nesterov method for optimization by default.
\item GiFt~\cite{liu2024gift}: it generates an initial placement with graph filtering and then passes it to DREAMPlace for optimization. We use the official implementation integrated into DREAMPlace by the authors (DREAMPlace 4.3.0~\cite{dreamplace_repo}).
\item Xplace~\cite{liu2024xplace}: a GPU placement framework. It accelerates placement with operator-level optimizations, schedules the smoothing parameter according to the overflow, and schedules the density weight according to the change in wirelength.
\item RePlAce~\cite{cheng2019replace}: a CPU placer. Based on the electrostatic model of ePlace, it first performs a trial placement and sets the upper bound on the growth of the density weight in stages according to the transition points of the wirelength curve.
\end{enumerate}
Each baseline uses its own internal overflow estimate to decide when to stop, with the stopping overflow set to 0.10. If any run on a design under this setting has an evaluator overflow above 0.1, that design uses 0.08 instead; this applies to 18 designs for RePlAce and to superblue6 and superblue16 of DAC2012 for Xplace. On ISPD2011 and DAC2012, Xplace uses the target density of 0.9 and the $1024\times1024$ grid of the DAC2012 configuration of DP, which is also the evaluation grid of these designs. All other parameters take the default values released with each baseline. RePlAce enables dynamic step-size adjustment, and on ISPD2011 and DAC2012 we disable the routability optimization that the DAC2012 configuration enables by default. Each of the five methods runs 3 times on each design, and the tables report the mean wirelength.

CEPlace is implemented in PyTorch, and the minimum-cost flow is solved on the CPU; all experiments run on the same server (dual-socket Intel Xeon Platinum 8380 and NVIDIA A100-SXM4-80GB). The three benchmark suites use the same set of parameters (Section~\ref{app:params} of the supplementary material). The update budget $T$ of each design, i.e., the upper limit on the total number of parameter updates, is determined by the reference iteration count $T_{\mathrm{DP}}$ of DP on that design (Section~\ref{app:params} of the supplementary material). The cluster position models are trained offline on a training pool of 240 cases, which consists of structural and coverage variants of the ISPD2005 chips, the original circuits of ISPD2006~\cite{nam2006ispd}, and structural variants of three of the ISPD2006 chips; the netlist of each design under test is excluded from the training set of its models, and the training pool contains no ISPD2011 or DAC2012 design (Section~\ref{app:training} of the supplementary material).

All methods are scored by the same evaluator: the exact HPWL is computed by \eqref{eq:hpwl}, and the overflow is computed by \eqref{eq:of} on the evaluation grid, both measured at the end of GP; a result whose evaluator overflow exceeds 0.1 is regarded as infeasible. Let $H_{\mathrm{CE}}$ and $H_{\mathrm{base}}$ denote the HPWL of CEPlace and a baseline, respectively. The average difference in the text is the arithmetic mean of the per-design $100(H_{\mathrm{CE}}/H_{\mathrm{base}} - 1)$; the Normalized row in Tables~\ref{tab:ispd2005}, \ref{tab:ispd2011}, and \ref{tab:dac2012} is the arithmetic mean of the per-design $H_{\mathrm{base}}/H_{\mathrm{CE}}$, which is 1 for CEPlace.

\subsection{\texorpdfstring{Comparison With State-of-the-Art Placers}{Comparison With State-of-the-Art Placers}}
\label{sec:exp-main}

\subsubsection{\texorpdfstring{Results on ISPD2005}{Results on ISPD2005}}
Table~\ref{tab:ispd2005} compares the wirelength of all methods on ISPD2005 at $\tau = 0.1$. CEPlace is 1.53\% shorter than DP on average, is shorter than DP on 6 of the 8 designs, and is the shortest of the five methods on all 6 of these designs. The two designs on which CEPlace is longer than DP are adaptec1 ($+1.6\%$) and bigblue1 ($+0.5\%$). All five methods satisfy the constraint on all 8 designs.
Relative to Xplace, CEPlace is 1.26\% shorter on average (6/8 designs).
The wirelength of RePlAce is 0.81\% shorter than that of DP on average and is shorter than DP on all 8 designs; relative to RePlAce, CEPlace is 0.73\% shorter on average (6/8 designs).
The wirelength of GiFt is 1.50\% longer than that of DP on average.

\begin{table}[!t]
\centering
\caption{Exact HPWL at the end of GP on ISPD2005 ($\times10^6$, $\tau = 0.1$, mean of 3 runs). Bold marks the shortest feasible result in each row, and underline marks the second shortest. Normalized: HPWL divided by that of CEPlace on each design, averaged over the designs.}
\label{tab:ispd2005}
\resizebox{\columnwidth}{!}{\begin{tabular}{@{}lrrrrr@{}}
\toprule
Design & DP & GiFt & Xplace & RePlAce & CEPlace \\
\midrule
adaptec1 & 70.62 & 70.98 & \underline{70.60} & \textbf{70.38} & 71.75 \\
adaptec2 & 79.34 & 78.88 & \underline{78.52} & 78.94 & \textbf{78.32} \\
adaptec3 & 186.20 & 187.85 & 186.13 & \underline{185.53} & \textbf{182.53} \\
adaptec4 & 168.77 & 172.41 & 168.42 & \underline{167.20} & \textbf{166.26} \\
bigblue1 & 87.56 & 87.72 & \underline{87.37} & \textbf{87.03} & 87.97 \\
bigblue2 & 131.30 & 133.94 & 131.08 & \underline{130.42} & \textbf{127.28} \\
bigblue3 & 292.00 & 301.95 & 291.75 & \underline{285.78} & \textbf{283.52} \\
bigblue4 & 728.13 & 752.96 & 725.13 & \underline{721.55} & \textbf{702.13} \\
\midrule
Average & 217.99 & 223.34 & 217.38 & \underline{215.85} & \textbf{212.47} \\
Normalized & 1.016 & 1.031 & 1.013 & \underline{1.008} & \textbf{1.000} \\
\bottomrule
\end{tabular}
}
\end{table}

\subsubsection{\texorpdfstring{Results on ISPD2011 and DAC2012}{Results on ISPD2011 and DAC2012}}
\label{sec:exp-ispd2011}
\label{sec:exp-dac2012}
Table~\ref{tab:ispd2011} shows that all five methods satisfy the constraint on the 8 designs of ISPD2011. CEPlace is 2.10\% shorter than DP on average and is shorter on 6 of the 8 designs; relative to GiFt and Xplace, it is 3.14\% (6/8 designs) and 1.54\% (6/8 designs) shorter, respectively.
The designs on which CEPlace is worse than DP are superblue15 ($+1.2\%$) and superblue18 ($+1.1\%$).  RePlAce is 2.56\% shorter than DP on average and is shorter on all 8 designs; CEPlace is 0.48\% longer than RePlAce on average and is shorter on 4 of the 8 designs. The gap is concentrated on superblue15 and superblue18 (CEPlace is 3.4\% and 5.1\% longer, respectively), which are also the two designs on which CEPlace is worse than DP.

\begin{table}[!t]
\centering
\caption{Exact HPWL at the end of GP on ISPD2011 ($\times10^6$, $\tau = 0.1$, mean of 3 runs). The fixed occupancy of non-rectangular fixed macros is counted by their component rectangles.}
\label{tab:ispd2011}
\resizebox{\columnwidth}{!}{\begin{tabular}{@{}lrrrrr@{}}
\toprule
Design & DP & GiFt & Xplace & RePlAce & CEPlace \\
\midrule
superblue1 & 245.23 & 245.59 & 243.61 & \textbf{239.07} & \underline{241.65} \\
superblue2 & 570.06 & 567.28 & 562.74 & \underline{556.45} & \textbf{547.21} \\
superblue4 & 199.28 & 198.52 & 198.39 & \textbf{194.70} & \underline{195.88} \\
superblue5 & 315.05 & 315.99 & 314.22 & \underline{310.36} & \textbf{305.08} \\
superblue10 & 525.54 & 536.11 & 523.96 & \underline{514.03} & \textbf{507.47} \\
superblue12 & 217.64 & 229.77 & 215.07 & \underline{209.46} & \textbf{205.96} \\
superblue15 & \underline{281.27} & 284.46 & 281.32 & \textbf{275.38} & 284.72 \\
superblue18 & 130.02 & 130.93 & \underline{129.43} & \textbf{125.10} & 131.46 \\
\midrule
Average & 310.51 & 313.58 & 308.59 & \underline{303.07} & \textbf{302.43} \\
Normalized & 1.022 & 1.034 & 1.016 & \textbf{0.996} & \underline{1.000} \\
\bottomrule
\end{tabular}
}
\end{table}

Table~\ref{tab:dac2012} shows that all five methods satisfy the constraint on the 8 designs of DAC2012.
CEPlace is 2.53\% shorter than DP on average and is shorter on 6 of the 8 designs; relative to GiFt and Xplace, it is 3.12\% (7/8 designs) and 2.19\% (6/8 designs) shorter, respectively.
The designs on which CEPlace is worse than DP are superblue14 ($+1.4\%$) and superblue16 ($+0.001\%$). RePlAce is 2.26\% shorter than DP on average and is shorter on all 8 designs; relative to RePlAce, CEPlace is 0.28\% shorter on average (5/8 designs).

\begin{table}[!t]
\centering
\caption{Exact HPWL at the end of GP on DAC2012 ($\times10^6$, $\tau = 0.1$, mean of 3 runs).}
\label{tab:dac2012}
\resizebox{\columnwidth}{!}{\begin{tabular}{@{}lrrrrr@{}}
\toprule
Design & DP & GiFt & Xplace & RePlAce & CEPlace \\
\midrule
superblue3 & 283.47 & 285.23 & 282.50 & \underline{276.98} & \textbf{270.91} \\
superblue6 & 299.72 & 302.80 & 297.45 & \underline{294.68} & \textbf{291.42} \\
superblue7 & 355.25 & 358.66 & 356.77 & \underline{345.98} & \textbf{343.98} \\
superblue9 & 203.86 & 208.77 & 205.20 & \textbf{198.98} & \underline{199.40} \\
superblue11 & 313.61 & 315.03 & 312.15 & \underline{305.92} & \textbf{302.69} \\
superblue14 & 206.50 & 205.87 & \underline{204.37} & \textbf{202.20} & 209.30 \\
superblue16 & 238.95 & 241.29 & \underline{237.91} & \textbf{233.47} & 238.95 \\
superblue19 & 133.76 & 132.18 & 132.76 & \underline{130.72} & \textbf{126.34} \\
\midrule
Average & 254.39 & 256.23 & 253.64 & \underline{248.62} & \textbf{247.87} \\
Normalized & 1.026 & 1.033 & 1.023 & \underline{1.003} & \textbf{1.000} \\
\bottomrule
\end{tabular}
}
\end{table}

Table~\ref{tab:runs} in the supplementary material gives the mean and standard deviation over the 3 runs on each design. Of the 24 designs, CEPlace is shorter than DP, GiFt, Xplace, and RePlAce on 18, 19, 18, and 15 designs, respectively; on 18, 19, 17, and 15 of these designs, the difference between the two means is larger than the sum of the two standard deviations.

\subsubsection{\texorpdfstring{Scalability and Runtime}{Scalability and Runtime}}
\label{sec:exp-runtime}
\begin{figure}[!t]
\centering
\subfloat[Wirelength difference relative to DP]{\includegraphics[width=\columnwidth]{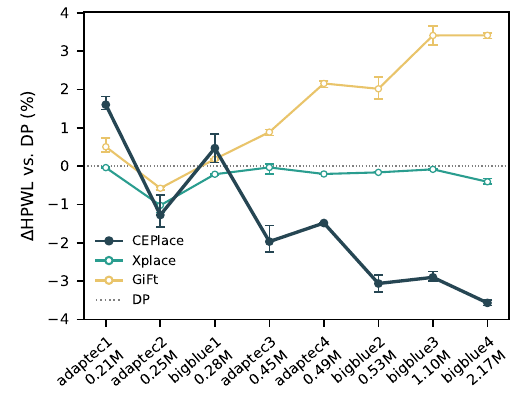}}\\
\subfloat[End-to-end runtime]{\includegraphics[width=\columnwidth]{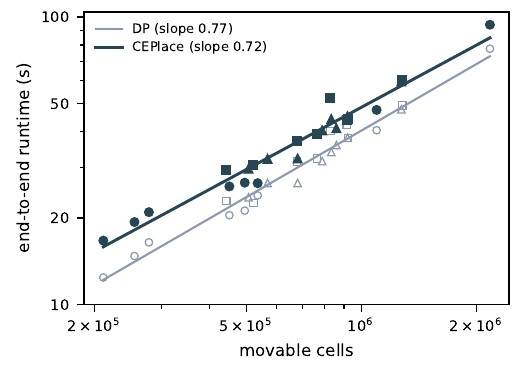}}
\caption{Wirelength and runtime versus design size. (a) HPWL at the end of GP relative to DP on the designs of ISPD2005 ($\tau = 0.1$), sorted by the number of movable cells given below each name; the lines connect the means of 3 runs, and the error bars give the minimum and maximum over the runs. Negative values indicate wirelength shorter than that of DP. (b) End-to-end runtime of DP (hollow markers) and CEPlace (filled markers) on the 24 designs of ISPD2005, ISPD2011, and DAC2012 (runs executed serially, median of 3 runs); the lines are least-squares fits on log scales, and the legend gives the slopes.}
\label{fig:scale}
\end{figure}

On these 24 designs, the more movable cells a design has, the larger the wirelength reduction of CEPlace relative to DP tends to be; the gap between Xplace and DP stays roughly unchanged with design size. Fig.~\ref{fig:scale}(a) shows this trend on the 8 designs of ISPD2005, sorted by the number of movable cells: the difference of CEPlace relative to DP goes from $+1.60\%$ on adaptec1 to $-3.57\%$ on bigblue4, that of Xplace stays between $-1.03\%$ and $-0.04\%$, and that of GiFt rises from $+0.50\%$ on adaptec1 to $+3.41\%$ on bigblue4. Fig.~\ref{fig:layout-big} in the supplementary material shows the placements of the five methods on the three largest designs, bigblue2, bigblue3, and bigblue4.
Over the 24 designs, on the 6 designs with fewer than $5\times10^5$ movable cells, the average difference of CEPlace relative to DP is $-0.26\%$ (shorter on 3/6 designs); on the 14 designs with $5\times10^5$ to $10^6$ movable cells, it is $-2.33\%$ (11/14 designs); on the 4 designs with more than $10^6$ movable cells, it is $-3.75\%$ (4/4 designs). The Spearman rank correlation between the number of movable cells and the relative difference is $-0.62$; computed within each benchmark suite, it is $-0.93$, $-0.69$, and $-0.12$ on ISPD2005, ISPD2011, and DAC2012, respectively, and 7 of the 8 DAC2012 designs have $5\times10^5$ to $10^6$ movable cells.
With DP also as the reference, Xplace is $-0.33\%$, $-0.44\%$, and $-0.31\%$ on the three groups, and GiFt is $+0.64\%$, $+0.62\%$, and $+3.34\%$.

Table~\ref{tab:runtime} gives the runtime split by device on the 8 designs of ISPD2005\footnote{The end-to-end runtime is the elapsed time from reading the design to writing the placement. The CPU and GPU segments are counted by execution stage: for CEPlace, the CPU segment consists of parsing, the bisection-based starting placement, cluster partitioning, minimum-cost flow, and result writing, and the GPU segment consists of model inference and optimization; for DP, the GPU segment is global placement, and the CPU segment is the rest. The starting-placement computation of CEPlace runs in parallel with model loading and compilation on the GPU, so the end-to-end runtime is smaller than the sum of the two segments. The timing allows reuse of the compilation cache, and the CPU part is bound to 32 cores.}.
Summed over the 8 designs, the CPU-segment, GPU-segment, and end-to-end runtimes of CEPlace are 1.36, 1.08, and 1.22 times those of DP, respectively; the largest ratio for a single segment on a single design is 1.82.
ISPD2011 and DAC2012 are timed in the same way, and their end-to-end runtimes are 1.21 and 1.23 times those of DP, respectively. Fig.~\ref{fig:scale}(b) shows that on the 24 designs, the end-to-end runtime of CEPlace is 1.04--1.35 times that of DP; with a fit on log scales, the exponents with which the runtimes of DP and CEPlace grow with the number of movable cells are 0.77 and 0.72, respectively.

\label{sec:exp-dpbudget}
The update budget $T$ of CEPlace is larger than the number of iterations of DP under the default setting in Table~\ref{tab:ispd2005} (Section~\ref{app:params} of the supplementary material). To test whether more iterations allow DP to catch up with CEPlace, we also let DP use more iterations. DP stops when the overflow reaches the threshold, so simply relaxing its iteration limit does not make it run longer. In DP, the upper bound $\mu_{\max}$ on the per-iteration growth factor of the density weight is 1.05 by default; we reduce $\mu_{\max}$ so that the density weight grows more slowly and DP runs more iterations, and we set the iteration limit to $T$.
CEPlace is also run with the smaller budgets $0.2T$, $0.4T$, $0.6T$, and $0.8T$, keeping 10 rounds and scaling the steps and the MCF interval of each round by the same factor. All settings are timed serially in the same way as Table~\ref{tab:runtime}.
Fig.~\ref{fig:qt} and Table~\ref{tab:dpbudget} in the supplementary material show that DP improves by at most 0.73\%, at 2.63 times $T_{\mathrm{DP}}$ iterations and 1.25 times its default runtime, and none of the settings reaches the limit $T$. Measured by the number of updates, CEPlace becomes shorter than DP under the default setting between $3T_{\mathrm{DP}}$ and $4T_{\mathrm{DP}}$. Measured by runtime, CEPlace gives longer wirelength than DP when it runs for at most 1.14 times the runtime of DP under the default setting, and the two curves cross at about 1.18 times. At the default budget $T$, which takes 1.22 times the runtime of DP, CEPlace is 0.81\% shorter than the best DP setting and is shorter on 5 of the 8 designs.

\begin{table}[!t]
\centering
\caption{Runtime by segment on ISPD2005 and its ratio to DP (runs executed serially, median of 3 runs).}
\label{tab:runtime}
\begin{tabular}{@{}lrrrrrr@{}}
\toprule
& \multicolumn{2}{c}{CPU segment} & \multicolumn{2}{c}{GPU segment} & \multicolumn{2}{c}{End-to-end} \\
\cmidrule(lr){2-3}\cmidrule(lr){4-5}\cmidrule(lr){6-7}
Design & s & $\times$DP & s & $\times$DP & s & $\times$DP \\
\midrule
adaptec1 & 13.8 & 1.70 & 5.1 & 1.22 & 16.7 & 1.34 \\
adaptec2 & 15.9 & 1.82 & 5.8 & 0.99 & 19.4 & 1.31 \\
adaptec3 & 21.5 & 1.50 & 6.1 & 1.01 & 25.7 & 1.26 \\
adaptec4 & 21.9 & 1.49 & 6.1 & 0.93 & 26.5 & 1.25 \\
bigblue1 & 17.1 & 1.78 & 6.1 & 1.04 & 20.9 & 1.27 \\
bigblue2 & 21.5 & 1.28 & 5.9 & 0.82 & 26.4 & 1.10 \\
bigblue3 & 39.4 & 1.22 & 11.0 & 1.45 & 47.5 & 1.18 \\
bigblue4 & 79.9 & 1.22 & 16.1 & 1.12 & 94.0 & 1.21 \\
\midrule
Total & 231 & 1.36 & 62 & 1.08 & 277 & 1.22 \\
\bottomrule
\end{tabular}

\end{table}

\begin{figure}[!t]
\centering
\subfloat[Number of updates]{\includegraphics[width=\columnwidth]{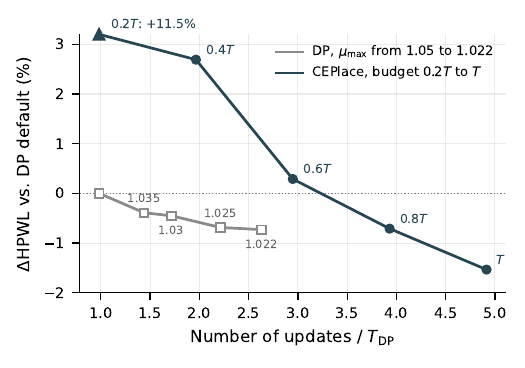}}\\
\subfloat[End-to-end runtime]{\includegraphics[width=\columnwidth]{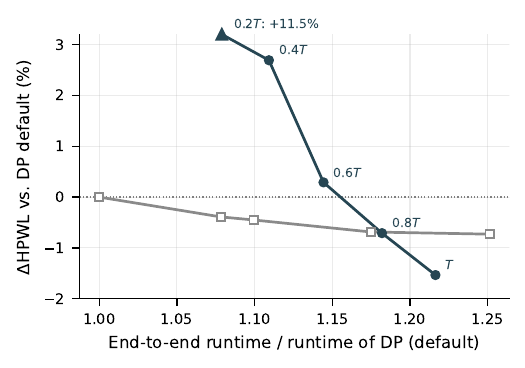}}
\caption{Wirelength versus (a) the number of updates, divided by $T_{\mathrm{DP}}$ (iterations for DP), and (b) the end-to-end runtime on the 8 designs of ISPD2005 ($\tau = 0.1$). The vertical axis is the average HPWL difference relative to DP under the default setting (mean of 3 runs per design); the runtime is summed over the 8 designs (median of 3 runs per design) and divided by that of DP under the default setting. Labels give $\mu_{\max}$ of DP and the update budget of CEPlace.}
\label{fig:qt}
\end{figure}

\subsection{Ablation and Parameter Sensitivity}
\label{sec:exp-ablation}

Table~\ref{tab:ablation} removes or replaces the components of CEPlace one at a time to examine the contribution of each component to wirelength. Each variant changes only one component, or, for Center and w/o Bisect, the starting-placement stage as a whole, and the other settings either remain unchanged or reallocate the budget by a predefined rule; the CEPlace column gives the results in Table~\ref{tab:ispd2005}. Removing or replacing any component increases the average wirelength. The largest increases come from the starting placement: replacing it with the center random start of DREAMPlace without cluster position prediction (Center) increases it by 9.8\%, and removing cluster position prediction increases it by 7.0\%. Disabling MCF spreading increases it by 6.7\% on the 6 feasible designs, and the other 2 designs are infeasible. The first three variants change the starting placement, and the others change the alternating stage on the $512\times512$ grid.

\begin{table*}[!t]
\centering
\caption{Component ablation on ISPD2005: exact HPWL at the end of GP ($\times10^6$, $\tau = 0.1$, mean of 3 runs). Bold: shortest feasible result in each row; parentheses: change relative to CEPlace; $^\dagger$: infeasible (evaluator overflow above 0.1); Normalized: mean ratio to CEPlace over all 8 designs, including infeasible results; Longer: feasible designs longer than CEPlace.}
\label{tab:ablation}
\footnotesize
\resizebox{\textwidth}{!}{\begin{tabular}{@{}lrrrrrrrrr@{}}
\toprule
Design & w/o Init & Center & w/o Bisect & w/o Collapse$_{1\text{--}9}$ & w/ Density$_{1\text{--}9}$ & w/o MCF & w/o Shift & Adam$\to$PDHG & CEPlace \\
\midrule
adaptec1 & \textbf{71.61} ($-$0.2\%) & 74.93 (+4.4\%) & 71.96 (+0.3\%) & 75.26 (+4.9\%) & 72.47 (+1.0\%) & 63.90$^\dagger$ & 72.80 (+1.5\%) & 71.94 (+0.3\%) & 71.75 \\
adaptec2 & 89.57 (+14.4\%) & 87.38 (+11.6\%) & 78.90 (+0.7\%) & 83.04 (+6.0\%) & 93.13 (+18.9\%) & 88.84 (+13.4\%) & 79.20 (+1.1\%) & 80.46 (+2.7\%) & \textbf{78.32} \\
adaptec3 & 195.35 (+7.0\%) & 197.04 (+7.9\%) & 184.27 (+1.0\%) & 188.04 (+3.0\%) & 182.99 (+0.3\%) & 209.68 (+14.9\%) & 185.77 (+1.8\%) & 186.21 (+2.0\%) & \textbf{182.53} \\
adaptec4 & 190.62 (+14.7\%) & 178.27 (+7.2\%) & 169.29 (+1.8\%) & 168.44 (+1.3\%) & 166.74 (+0.3\%) & 168.26 (+1.2\%) & 168.31 (+1.2\%) & 167.39 (+0.7\%) & \textbf{166.26} \\
bigblue1 & 90.76 (+3.2\%) & \textbf{87.35} ($-$0.7\%) & 88.81 (+1.0\%) & 89.09 (+1.3\%) & 87.80 ($-$0.2\%) & 88.06$^\dagger$ & 88.52 (+0.6\%) & 87.60 ($-$0.4\%) & 87.97 \\
bigblue2 & 130.61 (+2.6\%) & 140.43 (+10.3\%) & 128.25 (+0.8\%) & 128.49 (+1.0\%) & 129.72 (+1.9\%) & 127.64 (+0.3\%) & 128.50 (+1.0\%) & 128.05 (+0.6\%) & \textbf{127.28} \\
bigblue3 & 318.88 (+12.5\%) & 360.96 (+27.3\%) & 285.05 (+0.5\%) & 299.35 (+5.6\%) & 285.97 (+0.9\%) & 311.16 (+9.7\%) & 290.02 (+2.3\%) & 288.73 (+1.8\%) & \textbf{283.52} \\
bigblue4 & 715.72 (+1.9\%) & 775.50 (+10.4\%) & 713.07 (+1.6\%) & 726.23 (+3.4\%) & 712.95 (+1.5\%) & 708.46 (+0.9\%) & 715.86 (+2.0\%) & 712.42 (+1.5\%) & \textbf{702.13} \\
\midrule
Average & 225.39 & 237.73 & 214.95 & 219.74 & 216.47 & 220.75 & 216.12 & 215.35 & \textbf{212.47} \\
Normalized & 1.070 & 1.098 & 1.010 & 1.033 & 1.031 & 1.037 & 1.014 & 1.011 & \textbf{1.000} \\
Feasible & 8/8 & 8/8 & 8/8 & 8/8 & 8/8 & 6/8 & 8/8 & 8/8 & 8/8 \\
Longer & 7/8 & 7/8 & 8/8 & 8/8 & 7/8 & 6/8 & 8/8 & 7/8 & -- \\
\bottomrule
\end{tabular}
}
\end{table*}

\subsubsection{\texorpdfstring{Starting Placement}{Starting Placement}}
\label{sec:exp-samestart}
\begin{figure}[!t]
\centering
\includegraphics[width=\columnwidth]{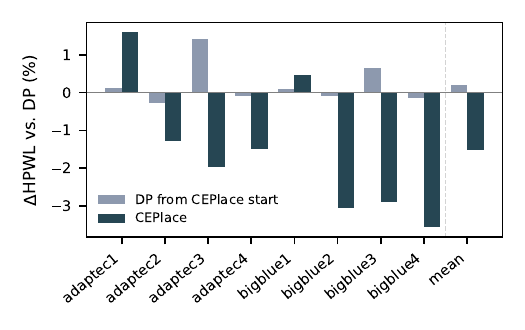}
\caption{Wirelength of DP started from the CEPlace starting placement (ISPD2005, $\tau = 0.1$). The vertical axis is the wirelength difference relative to the default setting of DP (mean of 3 runs). Gray bars are the results of DP started from the CEPlace starting placement with a stopping overflow of 0.10, with 1 run per design; dark bars are CEPlace. Negative values indicate wirelength shorter than the default setting of DP; lower is better.}
\label{fig:samestart}
\end{figure}

The starting placement provided by cluster position prediction is necessary for CEPlace, but giving it to DP alone brings no gain. w/o Init removes cluster position prediction and starts directly from the bisection-based starting placement, which increases the wirelength by 7.0\% on average, with increases of 14.4\%, 14.7\%, and 12.5\% on adaptec2, adaptec4, and bigblue3, respectively.
Center starts from the center random start of DREAMPlace, also without cluster position prediction, while bisection still runs to provide the groups for cluster shifts; it increases the wirelength by 9.8\% on average. The inference of cluster position prediction takes less than 1\% of the end-to-end runtime: in one timing window, the end-to-end runtime summed over the 8 designs is 271 s with the models and 269 s without them. w/o Bisect does not run recursive bisection: it starts from the center random start, keeps cluster position prediction with the same trained models, whose input features are computed from the center random start, and applies cluster shifts only at the 512-cluster level. Its wirelength increases by 1.0\% on average and is longer on all 8 designs, and its end-to-end runtime decreases by 45\%, from 271 s to 150 s in the same timing window.
We use the initial placement of the optimization stage of CEPlace as the initial solution of DP and keep the other settings unchanged; the wirelength of this starting placement is 2.2--3.0 times that of the final DP solution, and its overflow on the evaluation grid is 0.34--0.62.
Fig.~\ref{fig:samestart} shows that, starting from this placement, DP obtains a wirelength 0.21\% longer on average than the default setting of DP (i.e., DP in Table~\ref{tab:ispd2005}), so the two are comparable; when the optimization stage of CEPlace continues from the same starting placement, the wirelength is 1.53\% shorter on average than the default setting of DP and is shorter on 6 of the 8 designs. The starting placement is a prerequisite for the advantage of CEPlace, and the advantage itself comes from the optimization stage.

\begin{figure*}[!t]
\centering
\includegraphics[width=\textwidth]{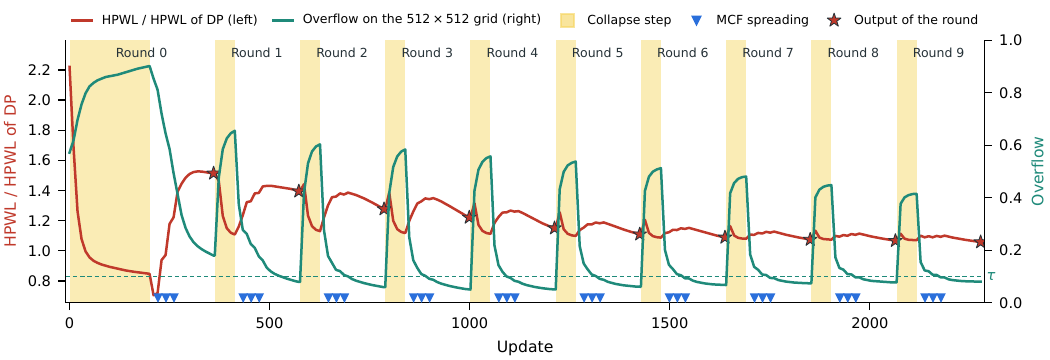}
\caption{Alternating stage of one run of CEPlace on adaptec1 ($\tau = 0.1$, recorded every 10 updates; Final refinement is not shown). The HPWL is divided by that of DP in Table~\ref{tab:ispd2005}, and the overflow is measured on the $512\times512$ grid. Shaded spans are Collapse steps, triangles mark MCF spreading, and stars mark the output of each round.}
\label{fig:ce-traj}
\end{figure*}

\begin{figure*}[!t]
\centering
\includegraphics[width=\textwidth]{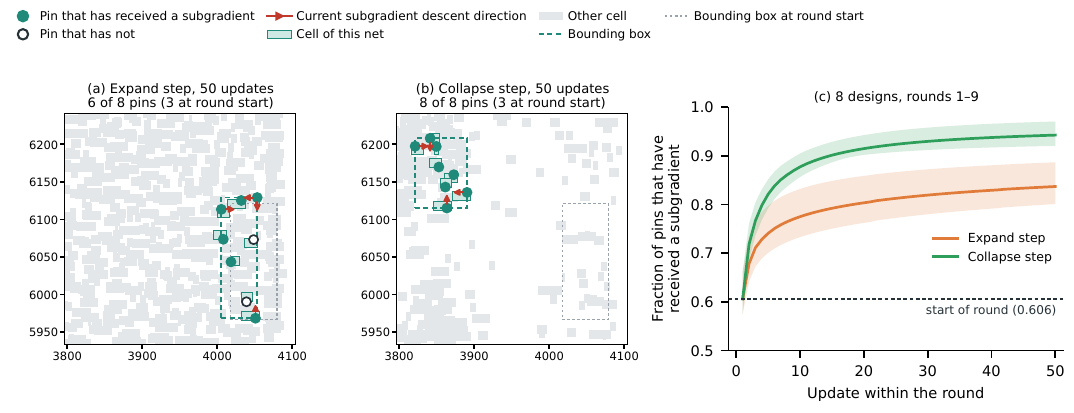}\\[4pt]
\includegraphics[width=\textwidth]{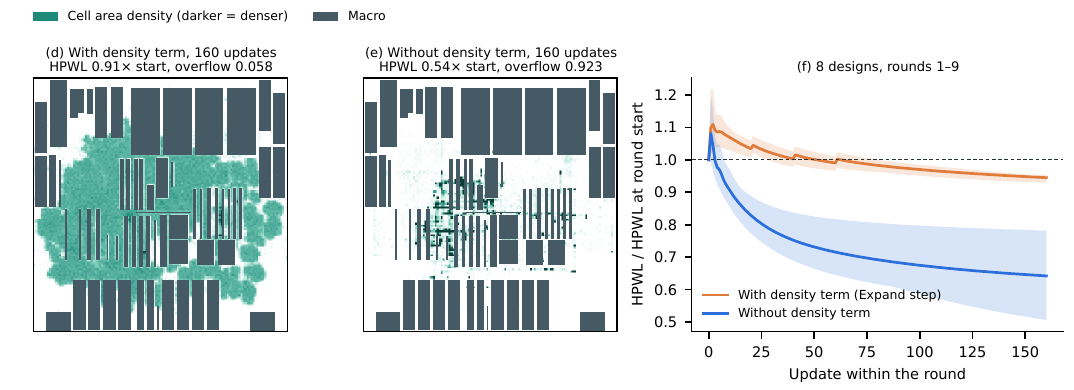}
\caption{Wirelength directions and the coupling between wirelength and overflow in rounds 1 to 9 on ISPD2005 (default parameters, $\tau = 0.1$). (a)--(c) Collapse step and Expand step started from the same placement. (a), (b) One 8-pin net of adaptec1 after 50 updates of each step in round 3, drawn with real cell sizes and coordinates in the same window. Filled dots mark pins that have received a nonzero HPWL subgradient at least once in the round, arrows show the current descent directions, and the dotted box is the bounding box of the net at the start of the round. (c) Fraction of the pins of the nets counted in the HPWL that have received a nonzero HPWL subgradient at least once; the dashed line is the fraction at the start of the round. (d)--(f) Expand step with and without the density term, started from the same placement. (d), (e) Cell area density of adaptec1 after 160 updates in round 3; the panel titles give the HPWL relative to the start of the round and the overflow on the $512\times512$ grid. (f) HPWL relative to the start of the round. (c) and (f) use one run of CEPlace per design; lines are means over the 8 designs, and bands give the minimum and maximum.}
\label{fig:diag}
\end{figure*}

\subsubsection{\texorpdfstring{Collapse Step}{Collapse Step}}
\label{sec:exp-mechanism}
w/o Collapse$_{1\text{--}9}$ removes only the Collapse steps of rounds 1 to 9 and extends the Expand steps of these rounds from 160 to 210 steps; the 200-step Collapse step and the 160-step Expand step of round 0 remain unchanged. The 450 removed updates are given exactly to the Expand steps.
This setting increases the wirelength by 3.3\% on average, with all 8 designs becoming longer, and all results are feasible.
w/ Density$_{1\text{--}9}$ keeps the Collapse steps of rounds 1 to 9 but adds the density term of~\eqref{eq:joint} on the $512\times512$ grid to their objective, with $\lambda$ taken from the end of the previous Expand step; the step size, the anchor boxes, and the number of steps are unchanged. The wirelength increases by 3.1\% on average and is longer on 7 of the 8 designs, with the largest increase of 18.9\% on adaptec2, and all results are feasible.

Fig.~\ref{fig:ce-traj} shows the alternating stage of one run on adaptec1. In each of rounds 1 to 9, the Collapse step raises the overflow on the $512\times512$ grid to 0.42--0.66, and the Expand step brings it back to 0.05--0.08. The HPWL at the output of the round decreases in every round, from 1.51 to 1.06 times that of DP. Fig.~\ref{fig:ce-full} in the supplementary material follows one run on bigblue4 from the bisection-based starting placement to the end of Final refinement and shows the placement after each stage.

Fig.~\ref{fig:diag}(a)--(c) measures how many pins the wirelength direction reaches in the Collapse step and in the Expand step. From the starting placement of each round, the Collapse step runs as in CEPlace, and the Expand step runs as a separate trial whose result is discarded. Fig.~\ref{fig:diag}(c) tracks the fraction of the pins of the nets counted in the HPWL that have received a nonzero subgradient at least once. This fraction is 0.606 at the start of the round; after 50 updates, it is 0.943 for the Collapse step and 0.837 for the Expand step, and removing only the density term from the Expand step gives 0.916. On the net of adaptec1 in Fig.~\ref{fig:diag}(a), (b), 3 of the 8 pins have a subgradient at the start of round 3; after 50 updates, 6 pins have received one in the Expand step and all 8 in the Collapse step. The Collapse step extends the wirelength direction to more pins within the same number of updates.
Fig.~\ref{fig:collapse-lr} in the supplementary material varies the step size of the Collapse step from $1.2\times10^{-3}$ to $1.2\times10^{-1}$. The HPWL relative to DP is $+4.61\%$ at $1.2\times10^{-3}$, reaches $-1.53\%$ and $-1.51\%$ at $2\times10^{-2}$ and $3\times10^{-2}$, and rises to $-0.61\%$ at $1.2\times10^{-1}$.

Fig.~\ref{fig:diag}(d)--(f) measures how much the density term limits the wirelength descent. From the starting placement of each round, the Expand step and the Expand step with $\lambda$ fixed to 0 and MCF spreading disabled each run 160 updates, and their results are discarded. Averaged over rounds 1 to 9 and the 8 designs, the Expand step holds the overflow near its target and reduces the HPWL by 5.5\% in 160 updates; without the density term, the HPWL decreases by 36\%, and it decreases in each of the 72 rounds while the overflow rises to 0.89. In round 3 of adaptec1 (Fig.~\ref{fig:diag}(d), (e)), the HPWL becomes 0.91 times that at the start of the round with an overflow of 0.058 with the density term, and 0.54 times with an overflow of 0.923 without it, and the cells gather into a few dense spots between the macros. The overflow term thus resists the wirelength-driven rearrangement, which matches the increase of w/ Density$_{1\text{--}9}$.

\subsubsection{\texorpdfstring{MCF Spreading}{MCF Spreading}}
\label{sec:exp-mcf}
\begin{figure}[!t]
\centering
\includegraphics[width=\columnwidth]{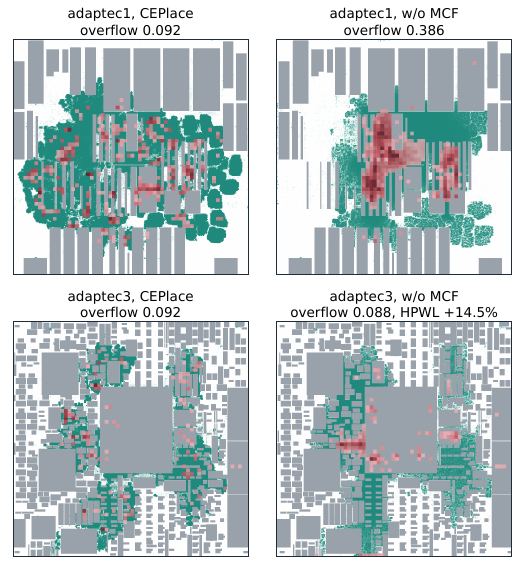}
\caption{Density distribution with and without MCF spreading (single run, evaluation grid). Gray marks macros, green marks the density of movable cells, and red marks the overflow (aggregated over $64\times64$ coarse blocks, logarithmic color scale). adaptec1 has the highest overflow among the two infeasible designs, and adaptec3 has the largest wirelength increase among the feasible designs; the wirelength differences in the panel titles are relative to CEPlace in the same row.}
\label{fig:ablation-ot}
\end{figure}

With MCF spreading disabled, 6 of the 8 designs are feasible: the overflow stalls at 0.39 on adaptec1 and at 0.11 on bigblue1.
The wirelength becomes longer on all 6 feasible designs: it increases by 9.7\%--14.9\% on adaptec2, adaptec3, and bigblue3, and by 0.3\%--1.2\% on the other 3 designs.
Fig.~\ref{fig:ablation-ot} shows that, with MCF spreading disabled, the overflow of adaptec1 concentrates in a connected overloaded region between the macro columns; adaptec3 satisfies the overflow constraint, but its cells spread farther along the channels between macros, and the wirelength increases.

\begin{figure*}[!t]
\centering
\includegraphics[width=0.85\textwidth]{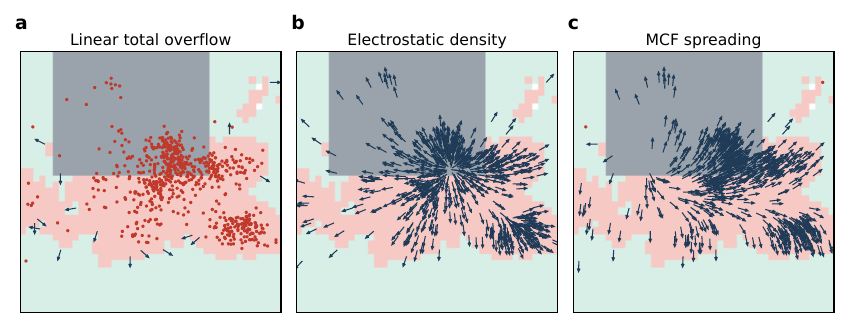}
\caption{Density directions on the starting placement of the Expand step in round 0 of adaptec1 (overflow 0.902 on the $512\times512$ grid), in a window of $40\times40$ bins. (a) Descent direction of the linear total overflow. (b) Descent direction of the electrostatic density energy, without filler cells. (c) Displacement field of MCF spreading. Pink bins are overloaded, green bins have remaining capacity, and gray bins are mostly covered by macros. Arrows show the directions of 700 randomly sampled cells with a common length, and red dots mark sampled cells without a direction.}
\label{fig:density-dir}
\end{figure*}

We compare three density directions inside overloaded regions: the descent direction of the linear total overflow, that of the electrostatic density, and the displacement field of MCF spreading. On the starting placements of the Expand step in rounds 0 and 3 of adaptec1, the plateau cells, whose expanded rectangles overlap only overloaded bins, account for 95.1\% and 73.0\% of the area of the cells that overlap at least one overloaded bin. Among them, the linear total overflow gives a direction to 0.01\% of the area, the electrostatic density to 100.0\%, and MCF spreading to 99.5\% and 98.4\% (Fig.~\ref{fig:density-dir} shows the three fields in one window of round 0). Inside overloaded regions, the linear total overflow thus gives almost no direction, and MCF spreading gives one to almost all of the plateau area.

\subsubsection{\texorpdfstring{Cluster Shift and Collapse-Step Solver}{Cluster Shift and Collapse-Step Solver}}
w/o Shift removes the cluster shifts and increases the wirelength by 1.4\% on average, with all 8 designs becoming longer.
Adam$\to$PDHG replaces the solver of the Collapse step with PDHG~\cite{chambolle2011pdhg}, computes the proximal operator of the $\max_p x_p - \min_p x_p$ term of each net exactly by sorting and prefix sums, uses a step-size parameter $\gamma = 0.03$, and keeps the number of steps and the anchor boxes unchanged; the wirelength increases by 1.1\% on average.

\subsubsection{Parameter Sensitivity}
We raise and lower each of the 7 main parameters by one level and run the resulting settings on ISPD2005; Table~\ref{tab:sensitivity} in the supplementary material lists the results.
All 14 settings give an average wirelength shorter than that of DP, with average differences ranging from $-0.48\%$ to $-1.51\%$, compared with $-1.53\%$ for the default setting.
The most sensitive parameters are the decay of the anchor-box radius and the step size of MCF spreading: changing the former from 0.82 to 0.9 and the latter from 0.5 to 1.0 raises the average difference relative to DP by 1.05 and 0.94 percentage points, respectively.

\section{Conclusion}
\label{sec:conclusion}

We propose CEPlace, a nonsmooth global placement framework that directly optimizes the exact HPWL and the linear total overflow on a grid.
Optimizing these exact metrics directly faces two difficulties. First, they give too few update directions, and local updates along these directions also rarely correct large-scale misplacement. Second, wirelength and overflow hold each other back when optimized together. Macro-aware cluster position prediction shifts each of the 512 clusters as a whole to its predicted position, which constructs the starting placement and corrects large-scale misplacement. On the $512\times512$ grid, the Collapse step removes the density term and rearranges cells along the HPWL subgradient within anchor boxes that tighten round by round, which extends the wirelength direction to interior pins and keeps the rearrangement free of the overflow term; the Expand step jointly optimizes wirelength and overflow, with two-level cluster shifts that move groups of cells and MCF spreading that supplies spreading directions inside overloaded regions. Final refinement continues the joint optimization on the evaluation grid.

All three benchmark suites use the same set of parameters.
Across 24 designs from ISPD2005, ISPD2011, and DAC2012, under an overflow bound of $\tau = 0.1$, CEPlace reduces the per-design average HPWL at the end of GP by 1.53\%, 2.10\%, and 2.53\%, respectively, relative to DREAMPlace 4.1, and obtains the shortest HPWL among the five methods on 15 of these designs.
On the four designs with more than $10^6$ movable cells, the HPWL is 3.75\% shorter than that of DREAMPlace 4.1 on average.
Meanwhile, the end-to-end runtime of CEPlace (excluding offline model training) is 1.21--1.23$\times$ that of DREAMPlace 4.1.

Future work mainly follows two directions: first, extending the direct optimization of exact metrics to routability- and timing-driven global placement; second, analyzing the convergence properties and dynamics of the Collapse--Expand alternating optimization.


\clearpage
\begin{center}{\LARGE Supplementary Material}\end{center}
\setcounter{section}{0}\renewcommand{\thesection}{S-\Roman{section}}
\setcounter{table}{0}\renewcommand{\thetable}{S-\Roman{table}}
\setcounter{figure}{0}\renewcommand{\thefigure}{S\arabic{figure}}
\setcounter{equation}{0}\renewcommand{\theequation}{S\arabic{equation}}
\renewcommand{\theHsection}{S\arabic{section}}\renewcommand{\theHtable}{S\arabic{table}}\renewcommand{\theHfigure}{S\arabic{figure}}\renewcommand{\theHequation}{S\arabic{equation}}%
\section{Hyperparameters}
\label{app:params}

Table~\ref{tab:params} lists the main default parameters used for the main results. The main results on ISPD2005, ISPD2011, and DAC2012 use the same configuration, and the changes for the ablation and sensitivity studies are described where they appear. The reference iteration count $T_{\mathrm{DP}}$ is the iteration count of one CPU run of DP with a stopping overflow of 0.07 on ISPD2005, and that of one GPU run with a stopping overflow of 0.10 on ISPD2011 and DAC2012.

\begin{table}[h]
\centering
\caption{Default parameters of CEPlace}
\label{tab:params}
\footnotesize
\begin{tabular}{@{}>{\raggedright\arraybackslash}p{0.2\columnwidth}>{\raggedright\arraybackslash}p{0.4\columnwidth}>{\raggedright\arraybackslash}p{0.32\columnwidth}@{}}
\toprule
Stage & Parameter & Value \\
\midrule
Budget & Total number of updates $T$; each step of the Collapse step and the Expand step and each MCF spreading count as one update & $5T_{\mathrm{DP}} - 60$ \\
Alternating optimization & Number of Collapse--Expand rounds $K$ & 10 \\
Collapse step & Adam step size & $2\times10^{-2}$ \\
 & Steps in round 0, $S_0$, without anchor box & 200 \\
 & Steps in round $k \ge 1$, $S_k$ & 50 \\
 & Anchor-box radius $r_k$ & $0.03 \cdot 0.82^{k-1}$ \\
Expand step & Grid & $512\times512$ \\
 & Steps per round $S_E$ & 160 \\
 & Adam step size & $1.2\times10^{-3}$ \\
 & Controller target $\tau_{\mathrm{CE}}$ & 0.1 \\
 & Controller $\eta$, interval & 0.3, 10 steps \\
 & Initial value $\lambda_0$ and range of $\lambda$ & 0.5, $[0.02, 5]$ \\
 & In-round selection tolerance $\epsilon$ & 0.05 \\
MCF spreading & Coarse grid $L$ & 64 \\
 & Application steps $\mathcal{J}$ & After the 21st, 41st, and 61st Adam updates of each round \\
 & Step size $\beta$ & 0.5 \\
 & Area quantization factor & $10^{12}$ \\
Cluster shifts & Step-size multiplier & 1.0 for 512-way clusters, 0.3 for bisection leaf blocks \\
Final refinement & Grid & $m_{\mathrm{DP}}$ \\
 & Controller target & $\tau/1.05$, where $\tau$ is the overflow bound \\
 & Step size & $1.2\times10^{-3}\cdot512/m_{\mathrm{DP}}$, cosine decay to 5\% \\
 & Selection tolerance $\epsilon_f$ & 0.04 \\
Recursive bisection & Range of the cell-area fraction of each side & $[0.15, 0.85]$ \\
 & Maximum balance relaxation factor, local density limit & 2.0, 1.0 \\
 & Cell count at which partitioning stops & 150 \\
 & Range of the core inset, upper limit on the average occupancy & 0\%--10\%, 0.8 \\
Cluster position prediction & Number of clusters & 512 \\
 & Upper limit $\Gamma$ on the clusters of a net that adds edges & 32 \\
 & Number of regions $G \times G$ & $16 \times 16$ \\
 & Masking threshold $\nu$ (free fraction) & 10\% \\
 & Standard deviation $\sigma_q$ of the soft label & 0.5 region widths \\
 & Repetitions $N_{\mathrm{rep}}$ of the attention block & 3 \\
 & Hidden dimension $d_h$ & 128 \\
 & Number of ensembled models $M$ & 3 \\
\bottomrule
\end{tabular}
\end{table}

Table~\ref{tab:ispd2011-budget} gives the reference iteration count and the update budget of each design in the three benchmark suites.

\begin{table}[h]
\centering
\caption{Reference iteration count $T_{\mathrm{DP}}$ and update budget $T = 5T_{\mathrm{DP}} - 60$ of each design. Horizontal rules separate ISPD2005, ISPD2011, and DAC2012.}
\label{tab:ispd2011-budget}
\footnotesize
\begin{tabular}{@{}lrr@{}}
\toprule
Design & $T_{\mathrm{DP}}$ & $T$ \\
\midrule
adaptec1 & 608 & 2980 \\
adaptec2 & 649 & 3185 \\
adaptec3 & 678 & 3330 \\
adaptec4 & 696 & 3420 \\
bigblue1 & 680 & 3340 \\
bigblue2 & 667 & 3275 \\
bigblue3 & 815 & 4015 \\
bigblue4 & 842 & 4150 \\
\midrule
superblue1 & 710 & 3490 \\
superblue2 & 694 & 3410 \\
superblue4 & 649 & 3185 \\
superblue5 & 749 & 3685 \\
superblue10 & 676 & 3320 \\
superblue12 & 953 & 4705 \\
superblue15 & 717 & 3525 \\
superblue18 & 705 & 3465 \\
\midrule
superblue3 & 711 & 3495 \\
superblue6 & 725 & 3565 \\
superblue7 & 758 & 3730 \\
superblue9 & 743 & 3655 \\
superblue11 & 704 & 3460 \\
superblue14 & 647 & 3175 \\
superblue16 & 685 & 3365 \\
superblue19 & 607 & 2975 \\
\bottomrule
\end{tabular}

\end{table}

\section{Training Data of the Cluster Position Models}
\label{app:training}

The training pool contains 240 cases, and Table~\ref{tab:train-pool} gives its composition.
The structural variants are produced by a discrete structure generator with 4 operations: swapping macro regions in groups, swapping macro corridors, swapping local macro patterns, and multi-level mixed rearrangement. Another class, the coverage variants, moves exactly 0, 1, 2, or 3 of the 8 largest macros, while the other macros still move by the rules of the above generator. The variants change only the macro positions, and all other files are byte-identical to those of the parent chip.

\begin{table}[h]
\centering
\caption{Training pool of the cluster position models}
\label{tab:train-pool}
\footnotesize
\begin{tabular}{@{}p{0.44\columnwidth}p{0.3\columnwidth}r@{}}
\toprule
Source & Chips & Cases \\
\midrule
ISPD2005 structural variants, 4 operations $\times$ 4 copies & adaptec1--3, bigblue1--4 & 112 \\
ISPD2005 coverage variants & Same as above & 44 \\
ISPD2005 adaptec4 structural variants & adaptec4 & 4 \\
ISPD2006 original circuits & adaptec5, newblue1--7 & 8 \\
ISPD2006 structural variants & newblue2, 4, 7 & 72 \\
\bottomrule
\end{tabular}
\end{table}

The 90-dimensional input feature of each cluster consists of four groups.
(i) Size and connectivity, 8 dimensions: the number of cells, the total area, the median and maximum cell areas, the number of pins, the number of intra-cluster nets, the number of inter-cluster nets, and the total weight of the inter-cluster nets, all on a log scale.
(ii) Geometry and capacity, 10 dimensions: the 2 coordinates of the cluster center in the bisection-based starting placement, the distance from this center to the nearest macro, and the free capacity of the bin of the $16\times16$ grid that contains the center; for the nets with fixed pins, the net-weighted average of the centers of their fixed-pin bounding boxes, which has 2 dimensions, the $\log(1+\cdot)$ of their total weight, and their fraction among the nets of the cluster; and the free capacities of the bins of the $16\times16$ and $4\times4$ grids that contain the above fixed-pin center, which have 2 dimensions.
(iii) The $8\times8$ global free-capacity map of the chip, 64 dimensions, which is identical for all clusters of the same chip.
(iv) Hierarchy, 8 dimensions: the position of the cluster in the hierarchy and its splitting status, and the area-weighted standard deviation of the coordinates of the cells in the cluster in the bisection-based starting placement.
The 8 dimensions of (i), together with the distance to the nearest macro and the free capacity of the bin containing the cluster center in (ii), 10 dimensions in total, are z-scored within each graph and clipped to $\pm5$.
Section~\ref{sec:cluster-pred} of the main text gives the cluster graph, the model structure, and the loss. The loss of the auxiliary split head has a weight of 0.25, and the classification, regression, and split losses are averaged over all clusters.

For each training set, $M=3$ models are trained with different random seeds, and their predictions are averaged at inference. The training sets follow one rule: when a chip $X$ of ISPD2005 is evaluated, the training set is the pool without any case of $X$, which contains 216--236 cases; when ISPD2011 and DAC2012 are evaluated, the training set is the whole pool of 240 cases. ISPD2011 and DAC2012 are not in the training set of any model.

The labels are the DREAMPlace global placement results on the training cases: the position target of each cluster is the area-weighted center of its cells.
All models are trained with AdamW for a fixed 3000 steps, with a learning rate of $5\times10^{-4}$, a weight decay of $10^{-5}$, and cosine decay to 5\% of the initial value. Each step uses 2 graphs, and the last checkpoint is used. Training also uses an auxiliary split head and the child-level graphs of up to three levels below the root level; inference uses only the position head on the 512-cluster root level.
The total training time of the 27 models is about 4.6 hours, which is a one-time offline cost and is not included in the runtime in Table~\ref{tab:runtime}.

\section{Parameter Sensitivity}

\begin{table}[h]
\centering
\caption{Parameter sensitivity on ISPD2005, with one run per setting, except the step size of the Collapse step, which uses the 3 runs per setting of Fig.~\ref{fig:collapse-lr}. Each entry is the average wirelength difference relative to DP at $\tau = 0.1$, followed in parentheses by the number of designs whose wirelength is longer than that of the default setting. The default setting gives $-1.53\%$.}
\label{tab:sensitivity}
\resizebox{\columnwidth}{!}{\begin{tabular}{@{}lll@{}}
\toprule
Parameter (default) & One level lower & One level higher \\
\midrule
Step size of the Collapse step (0.02) & 0.01: -0.86\% (7/8) & 0.03: -1.51\% (4/8) \\
Anchor-box radius $r_1$ (0.03) & 0.02: -0.90\% (7/8) & 0.045: -1.29\% (6/8) \\
Anchor-box radius decay (0.82) & 0.75: -1.37\% (4/8) & 0.9: -0.48\% (8/8) \\
MCF spreading interval (20) & 10: -1.11\% (6/8) & 40: -1.13\% (6/8) \\
MCF spreading step size $\beta$ (0.5) & 0.25: -1.21\% (6/8) & 1.0: -0.58\% (8/8) \\
Number of rounds (10) & 8: -0.86\% (7/8) & 12: -1.37\% (2/8) \\
Steps per Expand step (160) & 130: -1.32\% (6/8) & 190: -1.26\% (4/8) \\
\bottomrule
\end{tabular}
}
\end{table}

\section{\texorpdfstring{Wirelength of DP and CEPlace Under Different Budgets}{Wirelength of DP and CEPlace Under Different Budgets}}
\label{app:dpbudget}

\begin{table}[h]
\centering
\caption{Wirelength, number of updates, and runtime of DP and CEPlace on ISPD2005 ($\tau = 0.1$). Updates: number of updates (iterations for DP) divided by $T_{\mathrm{DP}}$. Runtime and $\Delta$HPWL: relative to DP under the default setting. Shorter: designs shorter than DP under the default setting. CEPlace vs.\ row: CEPlace with budget $T$ relative to the DP setting of the same row.}
\label{tab:dpbudget}
\footnotesize
\resizebox{\columnwidth}{!}{\begin{tabular}{@{}llrrrrr@{}}
\toprule
Method & Setting & Updates & Runtime & $\Delta$HPWL & Shorter & CEPlace vs.\ row \\
\midrule
DP & $\mu_{\max} = 1.05$ & 0.98 & 1.00 & 0.00\% & -- & -1.53\% (7/8) \\
 & $\mu_{\max} = 1.035$ & 1.44 & 1.08 & -0.39\% & 7/8 & -1.15\% (7/8) \\
 & $\mu_{\max} = 1.03$ & 1.72 & 1.10 & -0.45\% & 8/8 & -1.09\% (7/8) \\
 & $\mu_{\max} = 1.025$ & 2.21 & 1.17 & -0.69\% & 8/8 & -0.85\% (5/8) \\
 & $\mu_{\max} = 1.022$ & 2.63 & 1.25 & -0.73\% & 8/8 & -0.81\% (5/8) \\
\midrule
CEPlace & Budget $0.2T$ & 0.98 & 1.08 & +11.47\% & 0/8 & -- \\
 & Budget $0.4T$ & 1.97 & 1.11 & +2.69\% & 1/8 & -- \\
 & Budget $0.6T$ & 2.95 & 1.14 & +0.29\% & 4/8 & -- \\
 & Budget $0.8T$ & 3.93 & 1.18 & -0.71\% & 5/8 & -- \\
 & Budget $T$ & 4.91 & 1.22 & -1.53\% & 7/8 & -- \\
\bottomrule
\end{tabular}
}
\end{table}

\section{\texorpdfstring{Run-to-Run Variation}{Run-to-Run Variation}}
\label{app:runs}

\begin{table*}[!t]
\centering
\caption{Exact HPWL at the end of GP over the 3 runs on each design ($\times10^6$, $\tau = 0.1$), reported as mean $\pm$ standard deviation. Bold marks the shortest mean in each row.}
\label{tab:runs}
\footnotesize
\begin{tabular}{@{}llrrrrr@{}}
\toprule
Suite & Design & DP & GiFt & Xplace & RePlAce & CEPlace \\
\midrule
ISPD2005 & adaptec1 & 70.62$\pm$0.00 & 70.98$\pm$0.14 & 70.60$\pm$0.02 & \textbf{70.38$\pm$0.01} & 71.75$\pm$0.13 \\
 & adaptec2 & 79.34$\pm$0.01 & 78.88$\pm$0.03 & 78.52$\pm$0.20 & 78.94$\pm$0.01 & \textbf{78.32$\pm$0.36} \\
 & adaptec3 & 186.20$\pm$0.04 & 187.85$\pm$0.16 & 186.13$\pm$0.29 & 185.53$\pm$0.51 & \textbf{182.53$\pm$0.68} \\
 & adaptec4 & 168.77$\pm$0.44 & 172.41$\pm$0.16 & 168.42$\pm$0.01 & 167.20$\pm$0.01 & \textbf{166.26$\pm$0.03} \\
 & bigblue1 & 87.56$\pm$0.19 & 87.72$\pm$0.01 & 87.37$\pm$0.02 & \textbf{87.03$\pm$0.01} & 87.97$\pm$0.32 \\
 & bigblue2 & 131.30$\pm$0.05 & 133.94$\pm$0.38 & 131.08$\pm$0.01 & 130.42$\pm$0.02 & \textbf{127.28$\pm$0.29} \\
 & bigblue3 & 292.00$\pm$0.02 & 301.95$\pm$0.72 & 291.75$\pm$0.04 & 285.78$\pm$0.04 & \textbf{283.52$\pm$0.39} \\
 & bigblue4 & 728.13$\pm$0.02 & 752.96$\pm$0.54 & 725.13$\pm$0.55 & 721.55$\pm$0.01 & \textbf{702.13$\pm$0.50} \\
\midrule
ISPD2011 & superblue1 & 245.23$\pm$0.08 & 245.59$\pm$0.02 & 243.61$\pm$0.06 & \textbf{239.07$\pm$0.02} & 241.65$\pm$0.17 \\
 & superblue2 & 570.06$\pm$0.47 & 567.28$\pm$1.22 & 562.74$\pm$2.46 & 556.45$\pm$0.12 & \textbf{547.21$\pm$0.47} \\
 & superblue4 & 199.28$\pm$0.03 & 198.52$\pm$0.01 & 198.39$\pm$0.08 & \textbf{194.70$\pm$0.01} & 195.88$\pm$0.22 \\
 & superblue5 & 315.05$\pm$0.15 & 315.99$\pm$0.18 & 314.22$\pm$0.06 & 310.36$\pm$0.01 & \textbf{305.08$\pm$0.12} \\
 & superblue10 & 525.54$\pm$2.26 & 536.11$\pm$0.32 & 523.96$\pm$1.45 & 514.03$\pm$0.04 & \textbf{507.47$\pm$0.39} \\
 & superblue12 & 217.64$\pm$0.06 & 229.77$\pm$0.03 & 215.07$\pm$0.20 & 209.46$\pm$0.02 & \textbf{205.96$\pm$1.16} \\
 & superblue15 & 281.27$\pm$0.04 & 284.46$\pm$0.06 & 281.32$\pm$0.03 & \textbf{275.38$\pm$0.01} & 284.72$\pm$2.09 \\
 & superblue18 & 130.02$\pm$0.12 & 130.93$\pm$0.01 & 129.43$\pm$0.14 & \textbf{125.10$\pm$0.15} & 131.46$\pm$0.69 \\
\midrule
DAC2012 & superblue3 & 283.47$\pm$0.04 & 285.23$\pm$0.05 & 282.50$\pm$0.03 & 276.98$\pm$0.01 & \textbf{270.91$\pm$0.09} \\
 & superblue6 & 299.72$\pm$0.02 & 302.80$\pm$0.03 & 297.45$\pm$0.06 & 294.68$\pm$0.11 & \textbf{291.42$\pm$0.16} \\
 & superblue7 & 355.25$\pm$0.01 & 358.66$\pm$0.01 & 356.77$\pm$0.29 & 345.98$\pm$0.04 & \textbf{343.98$\pm$0.96} \\
 & superblue9 & 203.86$\pm$0.06 & 208.77$\pm$0.08 & 205.20$\pm$0.18 & \textbf{198.98$\pm$0.07} & 199.40$\pm$0.98 \\
 & superblue11 & 313.61$\pm$0.04 & 315.03$\pm$1.10 & 312.15$\pm$0.12 & 305.92$\pm$0.13 & \textbf{302.69$\pm$0.26} \\
 & superblue14 & 206.50$\pm$0.03 & 205.87$\pm$0.16 & 204.37$\pm$0.20 & \textbf{202.20$\pm$0.05} & 209.30$\pm$0.22 \\
 & superblue16 & 238.95$\pm$0.02 & 241.29$\pm$0.07 & 237.91$\pm$0.06 & \textbf{233.47$\pm$0.01} & 238.95$\pm$0.17 \\
 & superblue19 & 133.76$\pm$0.06 & 132.18$\pm$0.01 & 132.76$\pm$0.16 & 130.72$\pm$0.02 & \textbf{126.34$\pm$0.13} \\
\bottomrule
\end{tabular}

\end{table*}

\section{\texorpdfstring{Step Size of the Collapse Step}{Step Size of the Collapse Step}}
\label{app:collapse-lr}

\begin{figure}[!t]
\centering
\includegraphics[width=\columnwidth]{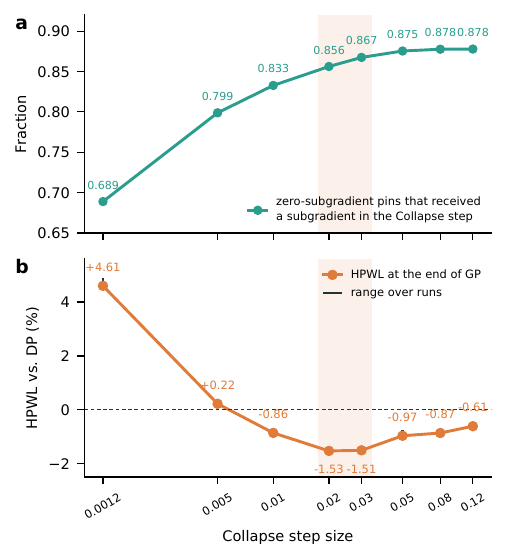}
\caption{Step size of the Collapse step on ISPD2005 ($\tau = 0.1$; one run per design in (a) and 3 runs per design in (b)), applied to all rounds. (a) Fraction of the pins with a zero HPWL subgradient at the start of the round that receive a nonzero subgradient at least once during the Collapse step, averaged over rounds 1 to 9 and the 8 designs. (b) HPWL at the end of GP relative to DP, averaged over the 8 designs and the runs; bars give the range over runs. The shaded span marks the step sizes from $2\times10^{-2}$ to $3\times10^{-2}$.}
\label{fig:collapse-lr}
\end{figure}

To relate the step size of the Collapse step to the final result, we set it to 8 values from $1.2\times10^{-3}$ to $1.2\times10^{-1}$ on ISPD2005, with all other parameters at their defaults ($\tau = 0.1$); the step size applies to all rounds, including round 0. For each value, one run per design measures, in rounds 1 to 9, the fraction of the pins with a zero HPWL subgradient at the start of the round that receive a nonzero subgradient at least once during the Collapse step, and 3 further runs per design give the HPWL at the end of GP. Fig.~\ref{fig:collapse-lr} shows both quantities. The fraction increases from 0.689 at $1.2\times10^{-3}$ to 0.856 at the default value of $2\times10^{-2}$ and 0.867 at $3\times10^{-2}$, and it stays between 0.875 and 0.878 from $5\times10^{-2}$ to $1.2\times10^{-1}$. The HPWL at the end of GP relative to DP decreases from $+4.61\%$ at $1.2\times10^{-3}$ to $-1.53\%$ at $2\times10^{-2}$ and $-1.51\%$ at $3\times10^{-2}$, and it increases to $-0.97\%$, $-0.87\%$, and $-0.61\%$ at $5\times10^{-2}$, $8\times10^{-2}$, and $1.2\times10^{-1}$. The shortest HPWL is obtained at the step sizes where the fraction stops increasing.

\section{\texorpdfstring{Density Directions Inside Overflow Plateaus}{Density Directions Inside Overflow Plateaus}}
\label{app:density-dir}

We compare three density directions on the same placement: the descent direction of the linear total overflow on the $512\times512$ grid, the descent direction of the electrostatic density energy used by ePlace and DP, and the displacement field of MCF spreading. The placements are the starting placements of the Expand step in rounds 0 and 3 of one run of CEPlace on adaptec1, whose overflow on the $512\times512$ grid is 0.902 and 0.585. The electrostatic direction is computed without filler cells and serves only as a measurement reference. On these placements, its direction for each movable cell agrees with that of the electric potential operator of DREAMPlace 4.3, with a median cosine of 1.0000. A cell has a direction if the magnitude of its direction is at least 1\% of the median magnitude over the cells at the boundary of the overloaded regions, that is, the cells whose expanded rectangles overlap both overloaded and other bins.

As in Section~\ref{sec:exp-mcf}, the plateau cells are the movable cells whose expanded rectangles $\hat R_i$ overlap only overloaded bins. In rounds 0 and 3, they account for 95.1\% and 73.0\% of the area of the movable cells whose expanded rectangles overlap at least one overloaded bin. Among the plateau cells, the linear total overflow gives a direction to 0.01\% of the area in both rounds, the electrostatic density to 100.0\%, and MCF spreading to 99.5\% and 98.4\%. The directions of 78\% and 60\% of the plateau area for the electrostatic density, and of 64\% and 57\% for MCF spreading, have a positive cosine with the direction from the bin containing the cell center to the nearest bin whose occupied area is below its capacity by more than 1\% of the bin area. Fig.~\ref{fig:density-dir} shows the three directions in one window of round 0.

\section{\texorpdfstring{Placements of the Largest ISPD2005 Designs}{Placements of the Largest ISPD2005 Designs}}
\label{app:layout}

\begin{figure*}[!t]
\centering
\includegraphics[width=\textwidth]{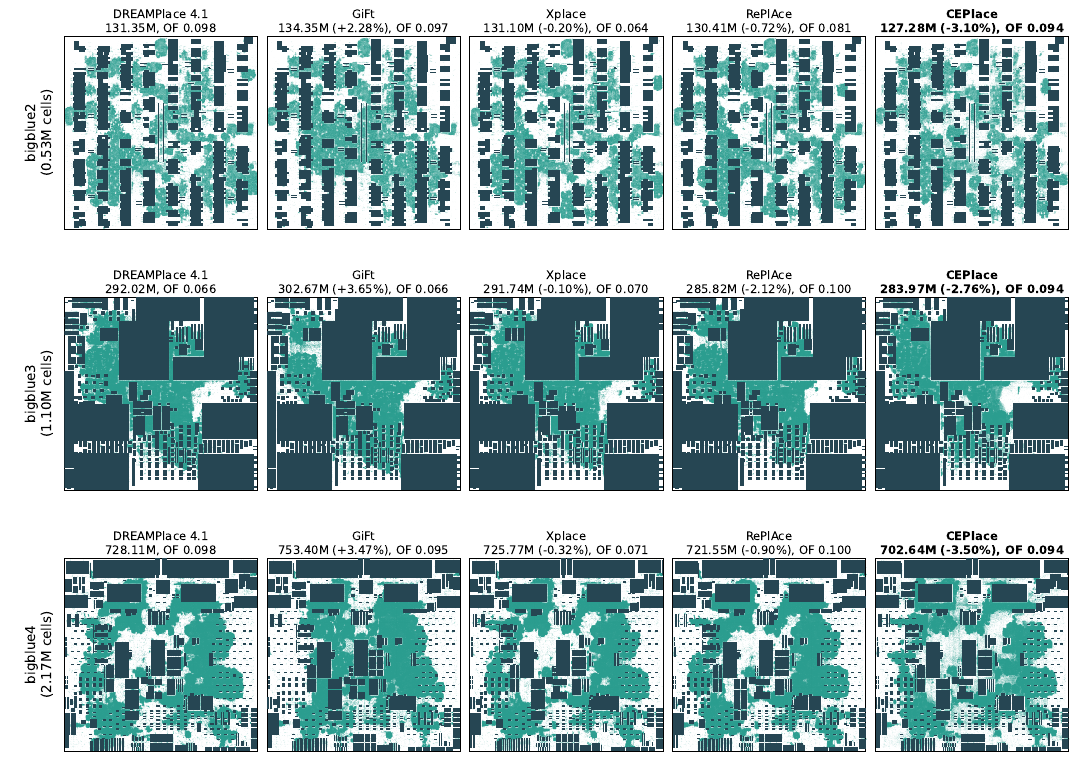}
\caption{Placements of bigblue2, bigblue3, and bigblue4 at the end of GP ($\tau = 0.1$), one design per row. Green points are the centers of movable cells, and dark rectangles are macros. DP and GiFt use seed 1000, Xplace and CEPlace use the first of their 3 runs, and the stopping overflow of RePlAce is selected as in Section~\ref{sec:setup}. The column titles give the HPWL ($\times10^6$), its difference relative to DP in the same row, and the overflow (OF) on the evaluation grid, which is $1024\times1024$ for bigblue2 and $2048\times2048$ for bigblue3 and bigblue4.}
\label{fig:layout-big}
\end{figure*}

Fig.~\ref{fig:layout-big} shows the placements of bigblue2, bigblue3, and bigblue4, the three largest designs of ISPD2005, at the end of GP for the five methods. In these runs, the HPWL of CEPlace is 3.10\%, 2.76\%, and 3.50\% shorter than that of DP, respectively, and is the shortest of the five methods on all three designs; all placements satisfy $\tau = 0.1$ on the evaluation grid.

\section{\texorpdfstring{A Complete Run on bigblue4}{A Complete Run on bigblue4}}
\label{app:ce-full}

\begin{figure*}[!t]
\centering
\includegraphics[width=\textwidth]{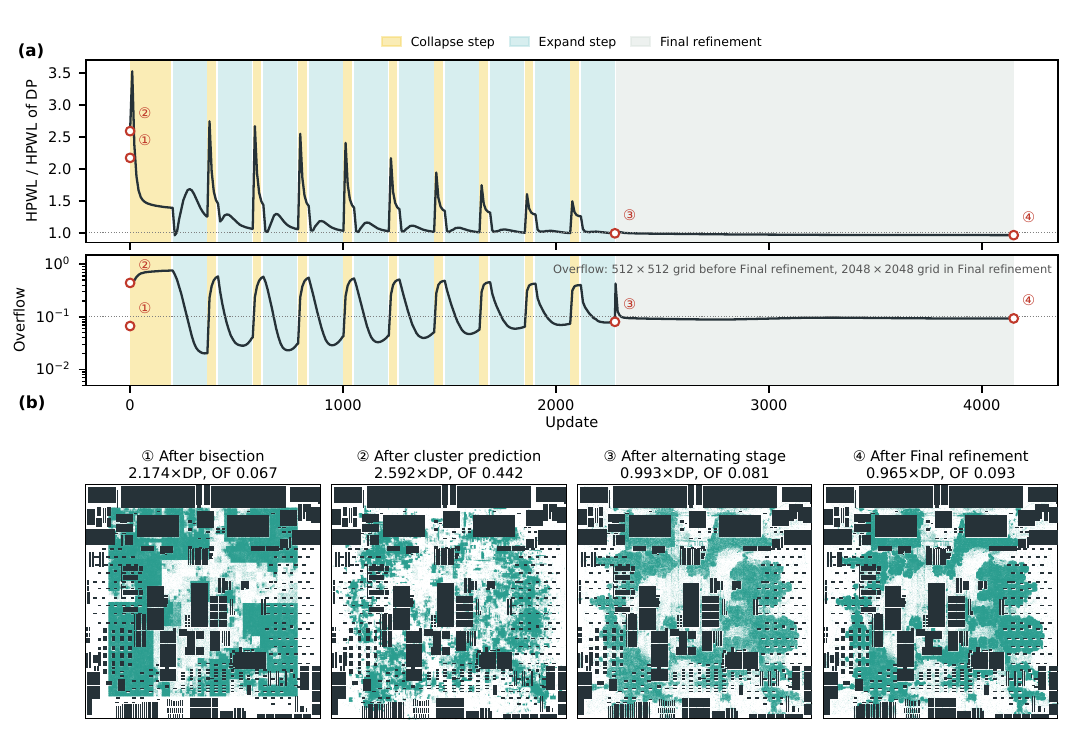}
\caption{One run of CEPlace on bigblue4 with the default parameters ($\tau = 0.1$). (a) HPWL divided by that of DP in Table~\ref{tab:ispd2005}, and overflow, over all updates; the overflow is measured on the $512\times512$ grid before Final refinement and on the $2048\times2048$ evaluation grid during Final refinement. Circles \textcircled{\scriptsize 1}--\textcircled{\scriptsize 4} mark the placements in (b). (b) Placements after recursive bisection, after cluster position prediction, at the end of the alternating stage, and after Final refinement. Green points are the centers of movable cells, and dark rectangles are macros; the panel titles give the HPWL relative to DP and the overflow (OF) on the grid of (a).}
\label{fig:ce-full}
\end{figure*}

Fig.~\ref{fig:ce-full} follows one run of CEPlace on bigblue4 from the bisection-based starting placement to the end of Final refinement. The bisection-based starting placement has an HPWL of 2.17 times that of DP and an overflow of 0.067 on the $512\times512$ grid. After cluster position prediction, the HPWL is 2.59 times that of DP and the overflow is 0.44. At the end of the alternating stage, the HPWL is 0.993 times that of DP, and the overflow is 0.081 on the $512\times512$ grid and 0.43 on the $2048\times2048$ evaluation grid. Final refinement reduces the overflow on the evaluation grid to 0.093 and the HPWL to 0.965 times that of DP.

\begin{thebibliography}{10}
\providecommand{\url}[1]{#1}
\csname url@samestyle\endcsname
\providecommand{\newblock}{\relax}
\providecommand{\bibinfo}[2]{#2}
\providecommand{\BIBentrySTDinterwordspacing}{\spaceskip=0pt\relax}
\providecommand{\BIBentryALTinterwordstretchfactor}{4}
\providecommand{\BIBentryALTinterwordspacing}{\spaceskip=\fontdimen2\font plus
\BIBentryALTinterwordstretchfactor\fontdimen3\font minus
  \fontdimen4\font\relax}
\providecommand{\BIBforeignlanguage}[2]{{%
\expandafter\ifx\csname l@#1\endcsname\relax
\typeout{** WARNING: IEEEtran.bst: No hyphenation pattern has been}%
\typeout{** loaded for the language `#1'. Using the pattern for}%
\typeout{** the default language instead.}%
\else
\language=\csname l@#1\endcsname
\fi
#2}}
\providecommand{\BIBdecl}{\relax}
\BIBdecl

\bibitem{lin2021dreamplace}
Y.~Lin, Z.~Jiang, J.~Gu, W.~Li, S.~Dhar, H.~Ren, B.~Khailany, and D.~Z. Pan,
  ``{DREAMPlace: Deep Learning Toolkit-Enabled GPU Acceleration for Modern VLSI
  Placement},'' \emph{IEEE Transactions on Computer-Aided Design of Integrated
  Circuits and Systems}, vol.~40, no.~4, pp. 748--761, 2021.

\bibitem{liu2024xplace}
L.~Liu, B.~Fu, S.~Lin, J.~Liu, E.~F.~Y. Young, and M.~D.~F. Wong, ``{Xplace: An
  Extremely Fast and Extensible Placement Framework},'' \emph{IEEE Transactions
  on Computer-Aided Design of Integrated Circuits and Systems}, vol.~43, no.~6,
  pp. 1872--1885, 2024.

\bibitem{lu2015eplace}
J.~Lu, P.~Chen, C.-C. Chang, L.~Sha, D.~J.-H. Huang, C.-C. Teng, and C.-K.
  Cheng, ``{ePlace: Electrostatics-Based Placement Using Fast Fourier Transform
  and Nesterov's Method},'' \emph{ACM Transactions on Design Automation of
  Electronic Systems}, vol.~20, no.~2, pp. 1--34, 2015.

\bibitem{hsu2013wa}
M.-K. Hsu, V.~Balabanov, and Y.-W. Chang, ``{TSV-Aware Analytical Placement for
  3-D IC Designs Based on a Novel Weighted-Average Wirelength Model},''
  \emph{IEEE Transactions on Computer-Aided Design of Integrated Circuits and
  Systems}, vol.~32, no.~4, pp. 497--509, 2013.

\bibitem{kahng2005aplace}
A.~B. Kahng and Q.~Wang, ``{Implementation and Extensibility of an Analytic
  Placer},'' \emph{IEEE Transactions on Computer-Aided Design of Integrated
  Circuits and Systems}, vol.~24, no.~5, pp. 734--747, 2005.

\bibitem{chen2008ntuplace3}
T.-C. Chen, Z.-W. Jiang, T.-C. Hsu, H.-C. Chen, and Y.-W. Chang, ``{NTUplace3:
  An Analytical Placer for Large-Scale Mixed-Size Designs With Preplaced Blocks
  and Density Constraints},'' \emph{IEEE Transactions on Computer-Aided Design
  of Integrated Circuits and Systems}, vol.~27, no.~7, pp. 1228--1240, 2008.

\bibitem{kim2012simpl}
M.-C. Kim, D.-J. Lee, and I.~L. Markov, ``{SimPL: An Effective Placement
  Algorithm},'' \emph{IEEE Transactions on Computer-Aided Design of Integrated
  Circuits and Systems}, vol.~31, no.~1, pp. 50--60, 2012.

\bibitem{kim2012complx}
M.-C. Kim and I.~L. Markov, ``{ComPLx: A Competitive Primal-dual Lagrange
  Optimization for Global Placement},'' in \emph{Proceedings of the 49th Annual
  Design Automation Conference}.\hskip 1em plus 0.5em minus 0.4em\relax ACM,
  2012, pp. 747--752.

\bibitem{lin2013polar}
T.~Lin, C.~Chu, J.~R. Shinnerl, I.~Bustany, and I.~Nedelchev, ``{POLAR:
  Placement Based on Novel Rough Legalization and Refinement},'' in \emph{2013
  IEEE/ACM International Conference on Computer-Aided Design (ICCAD)}.\hskip
  1em plus 0.5em minus 0.4em\relax IEEE, 2013, pp. 357--362.

\bibitem{brenner2005transport}
U.~Brenner and M.~Struzyna, ``{Faster and better global placement by a new
  transportation algorithm},'' in \emph{Proceedings of the 42nd Design
  Automation Conference (DAC)}.\hskip 1em plus 0.5em minus 0.4em\relax ACM
  Press, 2005, pp. 591--596.

\bibitem{struzyna2011flow}
M.~Struzyna, ``{Flow-based partitioning and position constraints in VLSI
  placement},'' in \emph{2011 Design, Automation \& Test in Europe}.\hskip 1em
  plus 0.5em minus 0.4em\relax IEEE, 2011, pp. 607--612.

\bibitem{agnihotri2007vaastu}
A.~R. Agnihotri and P.~H. Madden, ``{Fast Analytic Placement using Minimum Cost
  Flow},'' in \emph{2007 Asia and South Pacific Design Automation Conference
  (ASP-DAC)}.\hskip 1em plus 0.5em minus 0.4em\relax IEEE, 2007, pp. 128--134.

\bibitem{liu2024gift}
Y.~Liu, H.~Zhou, J.~Wang, F.~Yang, X.~Zeng, and L.~Shang, ``{The Power of Graph
  Signal Processing for Chip Placement Acceleration},'' in \emph{Proceedings of
  the 43rd IEEE/ACM International Conference on Computer-Aided Design}.\hskip
  1em plus 0.5em minus 0.4em\relax ACM, 2024, pp. 1--8.

\bibitem{chen2023sso}
P.~Chen, C.-K. Cheng, A.~Chern, C.~Holtz, A.~Li, and Y.~Wang, ``{Placement
  Initialization via Sequential Subspace Optimization with Sphere
  Constraints},'' in \emph{Proceedings of the 2023 International Symposium on
  Physical Design}.\hskip 1em plus 0.5em minus 0.4em\relax ACM, 2023, pp.
  133--140.

\bibitem{zhu2015nonsmooth}
W.~Zhu, J.~Chen, Z.~Peng, and G.~Fan, ``{Nonsmooth Optimization Method for VLSI
  Global Placement},'' \emph{IEEE Transactions on Computer-Aided Design of
  Integrated Circuits and Systems}, vol.~34, no.~4, pp. 642--655, 2015.

\bibitem{lee2025chipdiffusion}
V.~Lee, M.~Nguyen, L.~Elzeiny, C.~Deng, P.~Abbeel, and J.~Wawrzynek, ``{Chip
  Placement with Diffusion Models},'' in \emph{Proceedings of the 42nd
  International Conference on Machine Learning}, ser. Proceedings of Machine
  Learning Research, vol. 267.\hskip 1em plus 0.5em minus 0.4em\relax PMLR,
  2025, pp. 33\,499--33\,514.

\bibitem{hou2025transplace}
Y.~Hou, H.~Ye, S.~Yang, Y.~Zhang, S.~Xu, and G.~Song, ``{TransPlace:
  Transferable Circuit Global Placement via Graph Neural Network},'' in
  \emph{Proceedings of the 31st ACM SIGKDD Conference on Knowledge Discovery
  and Data Mining}.\hskip 1em plus 0.5em minus 0.4em\relax ACM, 2025.

\bibitem{lin2019dreamplace}
Y.~Lin, S.~Dhar, W.~Li, H.~Ren, B.~Khailany, and D.~Z. Pan, ``{DREAMPlace: Deep
  Learning Toolkit-Enabled GPU Acceleration for Modern VLSI Placement},'' in
  \emph{Proceedings of the 56th Annual Design Automation Conference
  2019}.\hskip 1em plus 0.5em minus 0.4em\relax ACM, 2019, pp. 1--6.

\bibitem{chen2020epist}
J.~Chen, Z.~Huang, Y.~Huang, W.~Zhu, J.~Yu, and Y.-W. Chang, ``{An Efficient
  EPIST Algorithm for Global Placement with Non-Integer Multiple-Height
  Cells},'' in \emph{2020 57th ACM/IEEE Design Automation Conference
  (DAC)}.\hskip 1em plus 0.5em minus 0.4em\relax IEEE, 2020, pp. 1--6.

\bibitem{viswanathan2007fastplace3}
N.~Viswanathan, M.~Pan, and C.~Chu, ``{FastPlace 3.0: A Fast Multilevel
  Quadratic Placement Algorithm with Placement Congestion Control},'' in
  \emph{2007 Asia and South Pacific Design Automation Conference}.\hskip 1em
  plus 0.5em minus 0.4em\relax IEEE, 2007, pp. 135--140.

\bibitem{spindler2008kraftwerk2}
P.~Spindler, U.~Schlichtmann, and F.~Johannes, ``{Kraftwerk2---A Fast
  Force-Directed Quadratic Placement Approach Using an Accurate Net Model},''
  \emph{IEEE Transactions on Computer-Aided Design of Integrated Circuits and
  Systems}, vol.~27, no.~8, pp. 1398--1411, 2008.

\bibitem{brenner2008bonnplace}
U.~Brenner, M.~Struzyna, and J.~Vygen, ``{BonnPlace: Placement of Leading-Edge
  Chips by Advanced Combinatorial Algorithms},'' \emph{IEEE Transactions on
  Computer-Aided Design of Integrated Circuits and Systems}, vol.~27, no.~9,
  pp. 1607--1620, 2008.

\bibitem{lu2013fftpl}
J.~Lu, P.~Chen, C.-C. Chang, L.~Sha, D.~J.-H. Huang, C.-C. Teng, and C.-K.
  Cheng, ``{FFTPL: An Analytic Placement Algorithm Using Fast Fourier Transform
  for Density Equalization},'' in \emph{2013 IEEE 10th International Conference
  on ASIC (ASICON)}.\hskip 1em plus 0.5em minus 0.4em\relax IEEE, 2013, pp.
  1--4.

\bibitem{lu2015eplacems}
J.~Lu, H.~Zhuang, P.~Chen, H.~Chang, C.-C. Chang, Y.-C. Wong, L.~Sha, D.~Huang,
  Y.~Luo, C.-C. Teng, and C.-K. Cheng, ``{ePlace-MS: Electrostatics-Based
  Placement for Mixed-Size Circuits},'' \emph{IEEE Transactions on
  Computer-Aided Design of Integrated Circuits and Systems}, vol.~34, no.~5,
  pp. 685--698, 2015.

\bibitem{cheng2019replace}
C.-K. Cheng, A.~B. Kahng, I.~Kang, and L.~Wang, ``{RePlAce: Advancing Solution
  Quality and Routability Validation in Global Placement},'' \emph{IEEE
  Transactions on Computer-Aided Design of Integrated Circuits and Systems},
  vol.~38, no.~9, pp. 1717--1730, 2019.

\bibitem{liu2022xplace}
L.~Liu, B.~Fu, M.~D.~F. Wong, and E.~F.~Y. Young, ``{Xplace: an extremely fast
  and extensible global placement framework},'' in \emph{Proceedings of the
  59th ACM/IEEE Design Automation Conference}.\hskip 1em plus 0.5em minus
  0.4em\relax ACM, 2022, pp. 1309--1314.

\bibitem{liao2023moreau}
P.~Liao, H.~Liu, Y.~Lin, B.~Yu, and M.~Wong, ``{On a Moreau Envelope Wirelength
  Model for Analytical Global Placement},'' in \emph{2023 60th ACM/IEEE Design
  Automation Conference (DAC)}.\hskip 1em plus 0.5em minus 0.4em\relax IEEE,
  2023, pp. 1--6.

\bibitem{chen2014excessive}
J.-L. Chen, Y.~Cui, and W.-X. Zhu, ``{Nesterov's Smoothing and Excessive Gap
  Methods for an Optimization Problem in VLSI Placement},'' \emph{Journal of
  the Operations Research Society of China}, vol.~2, no.~4, pp. 423--443, 2014.

\bibitem{chen2025hyperplace}
M.~Chen and T.-C. Wang, ``{HyperPlace: Harnessing a Large Language Model for
  Efficient Hyperparameter Optimization in GPU-Accelerated VLSI Placement},''
  \emph{ACM Transactions on Design Automation of Electronic Systems}, vol.~30,
  no.~6, pp. 1--27, 2025.

\bibitem{lu2026dacdmp}
C.~Lu, K.~Xue, R.-T. Chen, Y.~Shi, S.~Xu, M.~Yuan, C.~Qian, and Z.-H. Zhou,
  ``{Dynamic Algorithm Configuration for Global Placement},'' in
  \emph{Proceedings of the 2026 Design, Automation \& Test in Europe Conference
  (DATE)}, 2026.

\bibitem{evostage2026}
C.~Lu, K.~Xue, C.~Gao, Y.~Shi, S.~Xu, M.~Yuan, C.~Qian, and Z.-H. Zhou,
  ``{Advancing Automated Algorithm Design via Evolutionary Stagewise Design
  with LLMs},'' arXiv preprint arXiv:2603.07970, 2026.

\bibitem{lu2026pcpo}
C.~Lu, K.~Xue, S.~Xu, M.~Yuan, and C.~Qian, ``{Self-Evolving Algorithm-Design
  Agents: Escaping In-Context Evolutionary Stagnation via Population-Curated
  Policy Optimization},'' arXiv preprint arXiv:2609.38757, 2026.

\bibitem{nesterov2005smooth}
Y.~Nesterov, ``{Smooth Minimization of Non-Smooth Functions},''
  \emph{Mathematical Programming}, vol. 103, no.~1, pp. 127--152, 2005.

\bibitem{yue2026stochastic}
Y.-S. Yue, Y.-H. Dai, and H.~Yu, ``{An efficient stochastic subgradient method
  for the global placement problem in very large-scale integration circuits},''
  \emph{Journal of Global Optimization}, vol.~95, no.~3, pp. 863--892, 2026.

\bibitem{he2026padm}
B.~He, L.~Chen, Y.-H. Dai, and Z.~Peng, ``{A Nonconvex Nonsmooth PADM for the
  VLSI Placement Problem},'' \emph{Communications on Applied Mathematics and
  Computation}, vol.~8, no.~4, pp. 1307--1323, 2026.

\bibitem{caldwell2000capo}
A.~E. Caldwell, A.~B. Kahng, and I.~L. Markov, ``{Can Recursive Bisection Alone
  Produce Routable Placements?}'' in \emph{Proceedings of the 37th Design
  Automation Conference (DAC)}.\hskip 1em plus 0.5em minus 0.4em\relax ACM,
  2000, pp. 477--482.

\bibitem{gottesburen2024mtkahypar}
L.~Gottesb\"{u}ren, T.~Heuer, N.~Maas, P.~Sanders, and S.~Schlag, ``{Scalable
  High-Quality Hypergraph Partitioning},'' \emph{ACM Transactions on
  Algorithms}, vol.~20, no.~1, pp. 1--54, 2024.

\bibitem{dunlop1985terminal}
A.~E. Dunlop and B.~W. Kernighan, ``{A Procedure for Placement of Standard-Cell
  VLSI Circuits},'' \emph{IEEE Transactions on Computer-Aided Design of
  Integrated Circuits and Systems}, vol.~4, no.~1, pp. 92--98, 1985.

\bibitem{vaswani2017attention}
A.~Vaswani, N.~Shazeer, N.~Parmar, J.~Uszkoreit, L.~Jones, A.~N. Gomez,
  {\L}.~Kaiser, and I.~Polosukhin, ``{Attention Is All You Need},'' in
  \emph{Advances in Neural Information Processing Systems 30}.\hskip 1em plus
  0.5em minus 0.4em\relax Curran Associates, Inc., 2017, pp. 5998--6008.

\bibitem{lakshminarayanan2017simple}
B.~Lakshminarayanan, A.~Pritzel, and C.~Blundell, ``{Simple and Scalable
  Predictive Uncertainty Estimation using Deep Ensembles},'' in \emph{Advances
  in Neural Information Processing Systems 30}.\hskip 1em plus 0.5em minus
  0.4em\relax Curran Associates, Inc., 2017, pp. 6402--6413.

\bibitem{kingma2015adam}
D.~P. Kingma and J.~Ba, ``{Adam: A Method for Stochastic Optimization},'' in
  \emph{International Conference on Learning Representations (ICLR)}, 2015.

\bibitem{peyre2019cot}
G.~Peyr\'{e} and M.~Cuturi, ``{Computational Optimal Transport},''
  \emph{Foundations and Trends in Machine Learning}, vol.~11, no. 5--6, pp.
  355--607, 2019.

\bibitem{ortools}
L.~Perron and V.~Furnon, ``{OR-Tools},''
  \url{https://developers.google.com/optimization/}, Google, 2026, version
  9.15.

\bibitem{nam2005ispd}
G.-J. Nam, C.~J. Alpert, P.~Villarrubia, B.~Winter, and M.~Yildiz, ``{The
  ISPD2005 placement contest and benchmark suite},'' in \emph{Proceedings of
  the 2005 international symposium on Physical design}.\hskip 1em plus 0.5em
  minus 0.4em\relax ACM, 2005, pp. 216--220.

\bibitem{viswanathan2011ispd}
N.~Viswanathan, C.~J. Alpert, C.~Sze, Z.~Li, G.-J. Nam, and J.~A. Roy, ``{The
  ISPD-2011 routability-driven placement contest and benchmark suite},'' in
  \emph{Proceedings of the 2011 international symposium on Physical
  design}.\hskip 1em plus 0.5em minus 0.4em\relax ACM, 2011, pp. 141--146.

\bibitem{viswanathan2012dac}
N.~Viswanathan, C.~Alpert, C.~Sze, Z.~Li, and Y.~Wei, ``{The DAC 2012
  routability-driven placement contest and benchmark suite},'' in
  \emph{Proceedings of the 49th Annual Design Automation Conference}.\hskip 1em
  plus 0.5em minus 0.4em\relax ACM, 2012, pp. 774--782.

\bibitem{dreamplace_repo}
``{DREAMPlace} 4.3.0,''
  \url{https://github.com/limbo018/DREAMPlace/releases/tag/4.3.0}, 2025.

\bibitem{nam2006ispd}
G.-J. Nam, ``{ISPD 2006 Placement Contest: Benchmark Suite and Results},'' in
  \emph{Proceedings of the 2006 international symposium on Physical
  design}.\hskip 1em plus 0.5em minus 0.4em\relax ACM, 2006, pp. 167--167.

\bibitem{chambolle2011pdhg}
A.~Chambolle and T.~Pock, ``{A First-Order Primal-Dual Algorithm for Convex
  Problems with Applications to Imaging},'' \emph{Journal of Mathematical
  Imaging and Vision}, vol.~40, no.~1, pp. 120--145, 2011.

\end{thebibliography}
\end{document}